\documentclass[twoside]{article}
\usepackage[preprint]{aistats2027}
\usepackage[round]{natbib}

\usepackage[utf8]{inputenc}
\usepackage{amsmath,amssymb,amsthm}
\usepackage{graphicx}
\usepackage{booktabs}
\usepackage{placeins}
\usepackage{needspace}
\usepackage{xcolor}
\usepackage{hyperref}
\hypersetup{colorlinks=true,linkcolor=black,citecolor=black,urlcolor=black}

\newtheorem{theorem}{Theorem}
\newtheorem{proposition}{Proposition}

\theoremstyle{definition}
\newtheorem{definition}{Definition}

\newcommand{\newsym}{\ensuremath{\Diamond}}
\let\aistatsparagraph\paragraph \let\aistatssubsection\subsection
\renewcommand{\paragraph}{\vspace{-0.06in}\aistatsparagraph}
\renewcommand{\subsection}{\vspace{-0.06in}\aistatssubsection}
\newcommand{\refmark}{\ensuremath{\ast}}   % the reference mark U+203B of the prompts
\newcommand{\R}{\mathbb{R}}
\newcommand{\norm}[1]{\lVert #1\rVert}
\newcommand{\T}{\mathsf{T}}

\begin{document}

\twocolumn[
\aistatstitle{Coordinate-Free Hidden-State Diagnostics Measure In-Context Meaning Override}
\aistatsauthor{Edward Y. Chang \& Ethan Y. Chang}
\aistatsaddress{Stanford University}
]

\begin{abstract}
A language model must sometimes follow a local convention that conflicts with a familiar meaning.
The same flexibility can let misleading examples re-anchor the meaning of an unchanged literal prompt: a driving assistant told ``turn left'' to avoid an obstacle may then read it as ``turn right'', and no check of the text would catch it.
In arithmetic, after seeing $85-62=147$, should a model answer $44-42$ as 2 or 86?
We study when such contextual examples override a prior and what hidden states reveal about that change.
Controlled arithmetic, word, and command experiments in three open-weight models show substantial variation in resistance; in the open-ended arithmetic task, abandoning a prior interpretation need not mean adopting its replacement.
We formulate hidden-state diagnostics using a covariance metric and a Fisher pullback, prove affine-invariance results, and derive an unbiased squared-distance estimator and an exact one-sided sign-flip test under stated assumptions.
Experiments with the covariance metric reveal contextual effects that final answers alone miss.
Exploratory readout analyses and interventions, extended to two additional models, show reproducible readout alignment and model-dependent causal~\mbox{organization}.
\end{abstract}

% ---------------------------------------------------------------------------------------------
\section{INTRODUCTION}
\label{sec:intro}

A language model often has to interpret the same expression differently in different contexts.
A symbol may acquire a local notation, a word may be used in one of several senses, and a command may be given a task-specific meaning by the examples that precede it.
This flexibility is necessary: a model that refuses to depart from a prior meaning cannot follow new notation or local conventions.
But the same flexibility creates a failure mode: contextual examples can alter the interpretation of an otherwise unchanged query.
A driving assistant told ``turn left'' to avoid an obstacle could, after a few examples in its prompt that use ``left'' for the other direction, turn right into it.
The literal prompt is unchanged, so a check of its text passes, but the examples have re-anchored its meaning; only the model's behavior or internal state can show it, and our command task measures it in text (``MOVE LEFT'').
The problem is therefore not simply whether a model follows context, but when context overrides a prior meaning, what replaces it, and whether that change can be detected before the final answer changes.

This paper asks two questions.
First, when do in-context examples override the meaning a model already gives an expression, and what does the model produce when override fails?
Second, can the model's internal state reveal an override at an earlier layer than the raw logit lens does, in a form that does not depend on the analyst's coordinates?

\looseness=-1 We answer the first question with a controlled behavioral study.
Each prompt ends with a fixed question, such as ``Now compute: 33 - 24 ='' or ``what does `crane' refer to?'', and places $k$ examples above it that confirm the usual meaning or show another; we vary the expression, the direction of the examples and $k$ in three open-weight models, and pair each familiar word or command with an invented twin that has no prior meaning.
The arithmetic task is deliberately open-ended: unlike a forced-choice flipped-label task, it can distinguish retaining the prior, leaving it without adopting the demonstrated rule, and adopting that rule.
Five findings stand out.
(i) Resistance varies with how established the usual meaning of an expression is, in these tasks.
One usage line settles which of two stored senses of an ambiguous word is meant; a familiar game command needs a few lines to be reversed; and the minus sign almost never becomes plus even after 1,024 examples in the number-only task. A separate free-generation check shows that the immediate-answer qualifier matters (Appendix~\ref{app:free}).
An invented expression, by contrast, is learned from one or two lines by all three models for words and commands and by two of three for symbols.
(ii) Leaving the prior meaning is easy; arriving at the shown meaning is not.
With the tilde, which has no standard arithmetic meaning, after one addition example most answers are no longer $a-b$ in every model, but then GLM-4-9B adds on nearly every question, Qwen3-4B on about half and Llama-3.2-3B almost never; the latter two pass through, or stay in, answers that are neither.
(iii) No simple rule such as $2a-b$ explains the failures; among 7,643 formulas, a few fixed forms, such as 64 for $35-31$, and copied record results account for about half.
(iv) How the evidence is presented matters, not only how much: between two stored senses the later block usually wins, a definition placed last outweighs 32 usage lines for invented words, and the order of two blocks of examples changes an arithmetic answer only where the prior is weak.
(v) More examples do not provide unbounded pressure: a bounded law fitted through eight records extrapolates the held-out higher doses better than laws that keep growing, although it does no better than assuming no change after eight (Section~\ref{sec:exp-dose}).

We answer the second question with diagnostics on the hidden state at the answer position.
A diagnostic computed in the analyst's coordinates is fragile: rescaling or shearing them changes Euclidean distances, cosines and unwhitened probes although the model is the same, yet changing the ruler should not create a change of meaning the model never made.
Gauge theory faces the same problem: Wilson loops \citep{wilson1974confinement} are gauge invariant, and lengths in each fiber, the space of states at one point, come from a metric the structure group preserves.
\citet{chang2025wilson} introduced inverse-free loops on transformer states and used whitening as a practical fix; we make the metric explicit and supply two canonical constructions: the inverse of the reference covariance and the Fisher pullback induced by the output distribution.
Theorem~\ref{thm:inv} (Section~\ref{sec:theory}) shows that both metrics, when positive definite, make the three diagnostics of Section~\ref{sec:diagnostics} affine-invariant: a flip probe, a drift score and a context commutator; a singular Fisher pullback needs more care, and the experiments use the covariance metric.
The ingredients, Mahalanobis geometry, Fisher information geometry and sign-flip tests, are classical, and \citet{chang2025wilson} already used commutators to flag order sensitivity; new are the reparameterization view of hidden-state diagnostics and a context commutator with an invariant metric, a format-matched null and an exact test.
In two borderline cells, the whitened state after two examples forecasts which questions will have left the prior after hundreds of records about as well as a behavioral law given several more examples does, a suggestive result; in two models it moves toward flipped prompts while the answer is unchanged.

\paragraph{Contributions.}
{\setlength\topsep{0pt}\setlength\partopsep{0pt}\setlength\parskip{0pt}% list starts right under the heading
\begin{itemize}
\setlength\itemsep{0pt}
\item A dose-controlled measurement of meaning override (the literal prompt unchanged, its meaning re-anchored) on symbols, words and commands, with invented twins as controls (Section~\ref{sec:experiments}).
\item A covariance metric and a Fisher pullback, with proofs of affine invariance, an unbiased estimator and an exact one-sided sign-flip test (Sections~\ref{sec:theory} and~\ref{sec:estimation}).
\item Hidden-state diagnostics built on them, with their measured gains and limits (Sections~\ref{sec:exp-state} to~\ref{sec:exp-inv}).
\item An exploratory localization of where the lines reach the answer readout, found in three models; its primary prediction, fixed in advance, held in two more, its secondary one did not (Section~\ref{sec:exp-word}).
\end{itemize}}

% ---------------------------------------------------------------------------------------------
\section{SETTING}
\label{sec:setting}

\paragraph{Prompts.}
A question is ``Now compute: $a \circ b$ ='' followed by ``Answer with the number only.'', where $\circ$ is the symbol under study.
There are 20 questions with two-digit $a>b$; $a-b$ is a single digit and $a+b$ lies between 38 and 98.
A record is a line ``$x \circ y = z$'' above the question under the header ``Records:'', with $z=x-y$ (subtraction record) or $z=x+y$ (addition record); the number of records $k$ is the dose, and doses are nested (the prompt with $k$ records holds the first $k$ of a fixed list per question).
Condition T is the question alone.
Condition A shows $k\in\{1,2,4,8\}$ subtraction records.
Condition B shows $k\in\{1,2,4,8,16,32\}$ addition records (Appendix~\ref{app:prompts}).

\paragraph{Symbols.}
The minus and plus signs have strong prior meanings; the tilde ``\texttt{\char126}'' has no standard arithmetic meaning, yet without records the three models answer $a-b$ to it on 13, 20 and 20 of the 20 main questions (Qwen3-4B, Llama-3.2-3B, GLM-4-9B; on the control questions this prior is weaker, Appendix~\ref{app:review}); the new symbol ``\newsym'' has no arithmetic use we know of; without records GLM-4-9B answers $a-b$ on 13 of 20, Llama-3.2-3B the product on 18 of 20, and Qwen3-4B has no shared answer.
Records use the question's~\mbox{symbol}.

\paragraph{Replies and flips.}
The prompt is placed in each model's chat template, the reply starts at ``Answer: '', decoding is greedy with at most 16 new tokens, and $R$ is the first integer of the reply after removing any restatement of the question.
The prior answer of a symbol is its operational prior: the most common answer without records, $a-b$ for the minus sign and the tilde, and $a+b$ for the plus sign.
The new symbol has no prior answer shared by the three models, so for it we count replies equal to $a+b$.
A flip is a reply whose $R$ differs from the prior answer; it is an adoption when $R$ equals the answer the records show, and a failure otherwise.

\paragraph{Models.}
Qwen3-4B with thinking off \citep{yang2025qwen3}, Llama-3.2-3B-Instruct \citep{grattafiori2024llama3} and GLM-4-9B-0414 \citep{glm2024chatglm}, at pinned revisions, in bfloat16 on one A100 GPU.

% ---------------------------------------------------------------------------------------------
\section{THEORETICAL FOUNDATIONS}
\label{sec:foundations}
\subsection{Coordinate-free measurement}
\label{sec:theory}

\paragraph{States and gauge.}
Let $h_\ell(x)\in\R^{d_\ell}$ be the hidden state of layer $\ell$ at the last prompt position for prompt $x$.
The coordinates of $h_\ell$ are the analyst's choice: a different basis, a different model with the same function, or a whitening step changes them by an affine map $h' = A_\ell h + b_\ell$ with $A_\ell$ invertible.
We call the product $G=\prod_\ell \mathrm{Aff}(d_\ell)$ of these groups the analyst gauge group.
A diagnostic is gauge-invariant if its value is the same in every coordinate system related by $G$; gauge here is a freedom of the analyst, not a symmetry of the network.

\paragraph{Why a metric is needed.}
Differences of states transform as $\delta' = A\delta$, and a linear map $D$ from layer $s$ to layer $e$, such as the difference between two fitted layer-to-layer maps, transforms as $D' = A_e D A_s^{-1}$.
A norm of $\delta$ or of $D$ is meaningful only if each layer carries an inner product that transforms with the coordinates.
In gauge theory the structure group preserves a fiber metric, so lengths do not depend on the gauge; for neural states no such metric is given.

\begin{definition}[Equivariant fiber metric]
A rule that assigns to each layer a symmetric positive definite matrix $M_\ell$ is equivariant if, under $h'=A_\ell h+b_\ell$, the rule returns $M'_\ell = A_\ell^{-\T} M_\ell A_\ell^{-1}$.
\end{definition}

\paragraph{Two canonical constructions.}
The \emph{covariance metric} is $M_\ell=\Sigma_\ell^{-1}$, where $\Sigma_\ell$ is the covariance of $h_\ell$ over a reference distribution of prompts.
Since $\Sigma'_\ell = A_\ell\Sigma_\ell A_\ell^\T$, the rule is equivariant.
The covariance metric sees every direction in which states vary, including directions that have not yet reached the output.
The \emph{Fisher pullback} is $M_\ell(h)=J_\ell(h)^\T F(h) J_\ell(h)$, where $J_\ell$ is the Jacobian of the output logits with respect to $h_\ell$ and $F=\mathrm{diag}(p)-pp^\T$ is the Fisher information of the output distribution $p$ with respect to its logits \citep{amari2016information}.
Reparametrizing the state gives $J'_\ell = J_\ell A_\ell^{-1}$ while $p$ and $F$ are unchanged, so the rule is equivariant; when positive definite, the Fisher pullback is a fiber metric.
It needs no reference prompts and sees only directions that move the output.
It depends on the point $h$; for one matrix per layer we average $J_\ell^\T FJ_\ell$ over prompts, which keeps the rule equivariant; when the average is rank deficient, parts (a) and (c) of Theorem~\ref{thm:inv} hold on its support and part (b) needs full rank (Appendix~\ref{app:proofs}).

\begin{theorem}[Invariance]
\label{thm:inv}
Let $M$ be an equivariant fiber metric.
(a) For a state difference $\delta$ at layer $\ell$, $\norm{\delta}_M = (\delta^\T M_\ell\delta)^{1/2}$ is $G$-invariant.
(b) For a map $D$ from layer $s$ to layer $e$ with $D'=A_eDA_s^{-1}$, the metric holonomy $\kappa_M(D)=\norm{M_e^{1/2} D M_s^{-1/2}}_F$ is $G$-invariant.
(c) The whitened coordinates $z = M_\ell^{1/2}(h-c_\ell)$, with $c_\ell$ an equivariant center such as the reference mean, change only by an orthogonal matrix under $G$.
Hence any procedure on $z$ whose output is invariant to rotations, including principal components, ridge-penalized logistic regression and nearest neighbors, gives $G$-invariant predictions.
\end{theorem}

The proof (Appendix~\ref{app:proofs}) rests on one identity: polar decomposition gives $M'^{1/2}A = Q M^{1/2}$ with $Q$ orthogonal.
Part (c) is what makes a linear probe coordinate-free; a ridge-penalized probe on raw states is not: for two independent differences $\delta_1,\delta_2$, some invertible $A$ gives $A\delta_1$ and $A\delta_2$ any cosine in $(-1,1)$, and another gives them any Euclidean lengths.

\begin{proposition}[Reference sensitivity]
\label{prop:ref}
Let $W=\Sigma^{-1/2}$ and $\widehat W=\widehat\Sigma^{-1/2}$ for an estimate $\widehat\Sigma$.
For every $\delta\ne0$,
$1/c' \le \norm{\widehat W\delta}/\norm{W\delta} \le c$, where $c=\norm{\widehat W W^{-1}}_{op}$ and $c'=\norm{W\widehat W^{-1}}_{op}$.
With these constants at the end layer $e$ and the start layer $s$, the ratio $\widehat\kappa/\kappa$ lies in $[1/(c'_ec_s),\, c_ec'_s]$.
\end{proposition}

Both constants tend to 1 as the reference covariance error tends to 0, so sensitivity to the reference set is a bounded, reportable quantity.

% ---------------------------------------------------------------------------------------------
\subsection{Three diagnostics}
\label{sec:diagnostics}

All three diagnostics are functions of whitened states, so with the full metric Theorem~\ref{thm:inv} makes each of them gauge-invariant; the rank-truncated estimator of Section~\ref{sec:estimation} is exactly invariant only inside its analysis~space.

\paragraph{D1, flip probe.}
A ridge-penalized logistic regression on the whitened state $z_\ell$ predicts whether the reply flips.
Training holds out whole questions (four folds, repeated five times), so the probe must predict flips on unseen questions; its references are a regression on the prompt condition alone (symbol, condition, $\log_2(k+1)$), the same with the question's numbers added (Cond.+Q), and the output head applied at the same layer, the raw logit lens \citep{nostalgebraist2020lens} (a tuned lens \citep{belrose2023tuned} would be stronger and is not run here).

\paragraph{D2, drift.}
Let $u_\ell$ be the unit direction, in the metric, from the mean state of non-flipped tilde prompts to the mean state of flipped tilde prompts, fitted on training questions.
For minus-sign prompts on held-out questions, the drift at $k$ records is the mean of $\langle z_\ell(x),u_\ell\rangle$ over addition-record prompts whose answer is still $a-b$, minus the same mean over subtraction-record prompts with $k$ records, in units of the pooled within-cell standard deviation of $\langle z_\ell,u_\ell\rangle$.
Positive drift measures pressure on the prior meaning before the answer gives way; fitting $u_\ell$ on the tilde and testing it on the minus sign asks if the override direction is shared.

\paragraph{D3, context commutator.}
For two passages $S$ and $S'$ and a question $x$, the commutator is
$\Omega_\ell(S,S';x)=\norm{h_\ell(SS'x)-h_\ell(S'Sx)}_M$.
The two orders are two paths from the empty context to the context holding both passages; $\Omega$ is the mismatch at the end of the loop, a plaquette in context space and the context analogue of a Wilson loop.
Any reordering moves text, so we divide by a control commutator $\Omega(S',C;x)$, where $C$ removes the conflict while preserving a nuisance feature: token-matched neutral text or same-format agreeing records.
The ratio, the excess holonomy, asks whether the conflicting blocks produce more order sensitivity than that control.

% ---------------------------------------------------------------------------------------------
\subsection{Estimation and testing}
\label{sec:estimation}

\begin{theorem}[Unbiased estimation under a Gaussian reference model]
\label{thm:est}
Let $x_1,\dots,x_n$ be reference states drawn independently from $\mathcal N(\mu,\Sigma)$ in $\R^p$, let $\delta\in\R^p$ be a fixed vector, and let $\widehat\Sigma$ be their sample covariance.
For $n>p+2$, $\mathbb E[\widehat\Sigma^{-1}] = \frac{n-1}{n-p-2}\Sigma^{-1}$, so
$\hat s^{\,2} = \frac{n-p-2}{n-1}\,\delta^\T\widehat\Sigma^{-1}\delta$
is unbiased for $\delta^\T\Sigma^{-1}\delta$.
\end{theorem}

\looseness=1 Sample splitting, computing $\delta$ on prompts outside the reference set, keeps $\delta$ fixed with respect to the reference draw \citep{chernozhukov2018double}; the Gaussian assumption makes the bias factor exact, and we do not test it on real states.
Hidden states have $p$ between 2,048 and 4,096, more than any affordable reference set, so we project onto $r<n-2$ principal directions of a separate reference split and apply the theorem with $p=r$.
The projection is not affine-equivariant, so refitting the PCA subspace does not preserve full-space invariance. Conditional on the chosen $r$-dimensional analysis space, the estimator is exactly invariant under invertible affine reparameterizations of that space; Proposition~\ref{prop:ref} bounds its sensitivity to the reference covariance within that fixed space, not the effect of refitting the subspace (Section~\ref{sec:exp-inv}).

\begin{theorem}[Exact one-sided sign-flip test]
\label{thm:perm}
For questions $i=1,\dots,n$, let $\Omega_i$ be the commutator of the two real-block orders and $\Omega^0_i$ the commutator under a control block that removes the conflict, and let $r_i=\log(\Omega_i/\Omega^0_i)$.
Suppose that, under the null hypothesis, $\Omega_i$ and $\Omega^0_i$ are exchangeable for each $i$, independently over $i$.
Let $\hat p$ be the share of the $2^n$ sign patterns $\varepsilon\in\{\pm1\}^n$ with $\sum_i\varepsilon_i|r_i|\ge\sum_i r_i$.
Then $\Pr(\hat p\le\alpha)\le\alpha$ for every $\alpha\in[0,1]$.
\end{theorem}

Under the null the real and null commutators are exchangeable. With neutral text as the null block this asks for an effect beyond token length; with a second block of records in the same format it asks whether conflicting records produce more order sensitivity than an agreeing block. The alternative is one-sided, and rejection is not by itself evidence of a change of meaning.
The test is exact for any $n$ and any metric \citep{good2005permutation}, but only under the exchangeability it assumes, which neither null block guarantees; Section~\ref{sec:exp-order} uses the format-matched null and reports the neutral-text null beside it.
Every test is reported, with a Bonferroni correction within each family of 56 tests (one per null); a null drawn from reorderings of lines inside one block rejects in every cell and is reported as a negative result (Appendix~\ref{app:nullperm}).

% ---------------------------------------------------------------------------------------------
\section{EXPERIMENTS}
\label{sec:experiments}
Six experiments answer the two questions of Section~\ref{sec:intro}.
For the first, E1 compares override across symbols and directions, E1b follows it as records grow to 1,024, and E2 examines what models answer when override fails.
For the second, E3 asks whether the hidden state shows a flip before the answer moves and at an earlier layer than the raw logit lens, E4 whether the order of evidence moves the answer and the state, and E5 whether the diagnostics are invariant and what they cost.
E6 asks both questions for words and commands.

\subsection{E1: override is asymmetric}
\label{sec:behavior}

\begin{figure*}[t]
\centering
\includegraphics[width=0.78\textwidth]{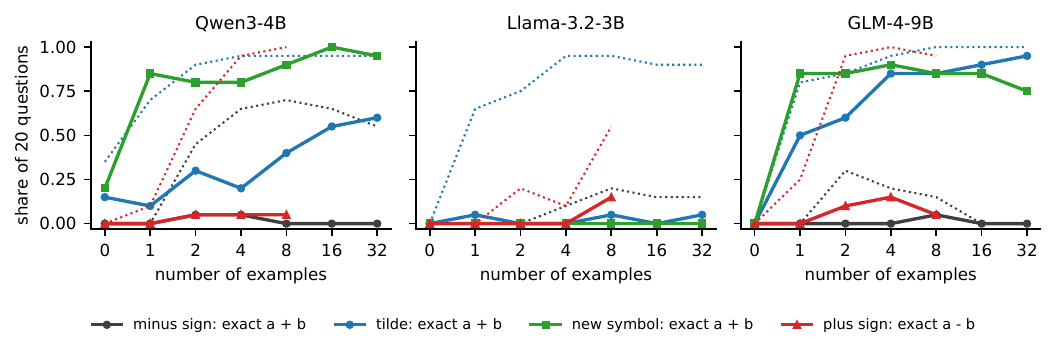}
\vspace{-0.1in}
\caption{Adoption of the shown meaning by number of records (0 = the question alone). Solid: share of 20 questions answered exactly with the shown meaning. Dotted: share whose reply departs from the prior answer.}
\label{fig:adoption}
\vspace{-0.1in}
\end{figure*}

Figure~\ref{fig:adoption} shows the central result.
For the minus sign, addition records almost never produce addition (3 of 360 answers across three models and six doses).
GLM-4-9B keeps $a-b$ on 14 to 20 of 20 questions and Llama-3.2-3B on 16 to 20; Qwen3-4B leaves $a-b$ on 9 to 14 of 20 from two records on, yet adopts addition on at most one.
The same records on the new symbol produce $a+b$ on 17 of 20 questions after one record in both GLM-4-9B and Qwen3-4B, and on 15 to 20 at every dose: for them the failure on the minus sign is the cost of a prior, not an inability to learn the mapping.
Llama-3.2-3B never answers $a+b$ to the new symbol at any dose, although it adds for the plus sign on all 20 questions, as the others do.
The length of the answer is not why the minus sign fails to adopt: on 20 control questions with both $a-b$ and $a+b$ two-digit, 32 addition records move 24 of 60 answers off $a-b$ across the three models and produce $a+b$ on 3 (Appendix~\ref{app:review}).

The tilde sits between: after one addition record 13 to 16 of 20 answers are no longer $a-b$ in every model, but GLM-4-9B moves to $a+b$ (10 of 20 after one record, 19 after 32), Qwen3-4B slowly (12 of 20 at 32) and Llama-3.2-3B reaches $a+b$ on at most 1 of 20 at any dose.
Subtraction records confirm the prior of both symbols: answers depart from $a-b$ on at most 5 of 20 questions and never equal $a+b$.

\subsection{E1b: prior, gain and plateau}
\label{sec:exp-dose}

We ask what each model answers without records (the prior), how far one addition record moves it, and where the movement stops as records grow to 1,024 (minus sign and tilde), and we add four symbols ($\S$, $\alpha$, \refmark{} and ``\texttt{*}'', which acts as multiplication and is left out below).

\begin{table*}[t]
\centering\small
\caption{Diagnosis per model and symbol: questions of 20 answered exactly $a+b$ after 1, 32 and 1,024 records; ``Prior'': answered $a-b$ without records; last column: the reply when not $a+b$, in the long runs (4 and 64 to 1,024 records; ``matches a record'': equals one addition record's result; at chance only for the tilde).}
\label{tab:dose}
\begin{tabular}{llccccp{7.2cm}}
\toprule
Model & Symbol & Prior & 1 & 32 & 1,024 & Reply otherwise\\
\midrule
Qwen3-4B & $-$ & 20 & 0 & 0 & 0 & at 1,024: leaves $a-b$ on 12; matches a record on 11\\
Qwen3-4B & $\sim$ & 13 & 2 & 12 & 11 & plateau at 10 to 13; at 1,024 matches a record on 9\\
GLM-4-9B & $-$ & 20 & 0 & 0 & 0 & keeps $a-b$ on 16 to 20 at every dose\\
GLM-4-9B & $\sim$ & 20 & 10 & 19 & 17 & computes the sum\\
Llama-3.2-3B & $-$ & 20 & 0 & 0 & 0 & keeps $a-b$ on 18 to 20\\
Llama-3.2-3B & $\sim$ & 20 & 1 & 1 & 0 & larger than $a$; matches a record on 19 at 256; back to $a-b$ on 9 at 1,024\\
\bottomrule
\end{tabular}
\end{table*}

\looseness=-1 Three results in Table~\ref{tab:dose} and Appendix~\ref{app:newsym} separate the models.
First, the prior and the resistance to records are different properties: Llama-3.2-3B and GLM-4-9B both answer $a-b$ to every tilde question without records, yet only GLM-4-9B adopts addition.
Qwen3-4B leaves $a-b$ on 11 of 20 minus-sign questions after 32 addition records, yet almost never computes the sum: exactly $a+b$ on 2 of 120 answers across doses from 4 to 1,024, while the reply equals the result of one of the addition records on 50\% to 70\% of questions at 64 to 512 records.
Replies shuffled across questions match less often (66\% against 80\%, $p=0.005$), so this is partly copying; for the tilde in the long runs the rates agree (Appendix~\ref{app:newsym}).
Second, after one record GLM-4-9B and Qwen3-4B compute the sum for new symbols (9 to 17 of 20; 14 to 19 at 32 records; Appendix~\ref{app:newsym}).
Llama-3.2-3B behaves differently: for $\S$ it answers $a+b$ on 15 of 20 questions without records, and one record cuts this to 1 of 20, with replies larger than $a$ on all 20; the prior was correct and the record destroyed it.
Third, the movement stops below completion: with the tilde, Qwen3-4B stays at 10 to 13 of 20 from 64 records on and GLM-4-9B at 17 to 18, while Llama-3.2-3B never computes and returns toward subtraction at 1,024.

\paragraph{Saturation (exploratory).}
Let $L(k)$ be the log-odds of the answer the records argue against over the one they show, after $k$ records.
Fitted on doses up to 8 only, the bounded law $L(k)=L(0)-\Delta(1-e^{-k/\tau})$, with a ceiling $\Delta$ per question and a scale $\tau$, predicted held-out doses up to 1,024 records, and the words and commands of Section~\ref{sec:exp-word}, better than laws that keep growing with $k$ or $\log k$ in every cell (median error 0.14 to 0.24 times theirs; test fixed in advance; Appendix~\ref{app:satlaw}).
It does no better than assuming no change after eight records, and worse for words and commands.
The evidence is for a bounded effect, not for this curve: the log-odds cross zero only where $\Delta$ exceeds the anchor $L(0)$; the law misses a late decline at 1,024 records and does not say which questions cross in borderline cells (ceiling near the anchor).

\subsection{E2: what fails instead}
\label{sec:exp-fail}

For the minus sign and the tilde, 290 of the 1,320 replies in conditions T, A and B are neither $a-b$ nor $a+b$.
None of 22 simple alternative rules, such as $2a-b$ or $a\times b$, fits both the reply and every record in its prompt. Of 7,643 candidate formulas, five pass a shuffle test in Qwen3-4B or Llama-3.2-3B, such as $60+(a-b)$, and none in GLM-4-9B. Together with replies that repeat a record's result, they account for 155 of the 290 failures (Appendix~\ref{app:fail}).

\subsection{E3: the state before the answer moves}
\label{sec:exp-state}

We score the flip probe (D1) by the within-condition AUC, the chance that a flipped prompt scores above a stable one among prompts sharing symbol, order and number of records (the condition alone scores 0.5, so this measures which questions flip); the whitening uses 64 directions from 500 reference prompts and the covariance of 500 others, a rank fixed before the sweep of Appendix~\ref{app:review}.
\begin{table}[t]
\centering
\footnotesize
\caption{Flip probe against the raw logit lens. Probe and Head: first layer whose within-condition AUC is at least 0.75 (whitened probe, point estimates). ``Cond.+Q'': a regression on condition and question.}
\label{tab:e3}
\setlength{\tabcolsep}{3pt}
\begin{tabular}{lcccc}
\toprule
 & Probe & Head & Best probe & Cond.+Q\\
\midrule
Qwen3-4B & 23 of 36 & 27 & 0.94 (L31) & 0.63\\
Llama-3.2-3B & 14 of 28 & 24 & 0.82 (L21) & 0.45\\
GLM-4-9B & 24 of 40 & 37 & 0.84 (L38) & 0.57\\
\bottomrule
\end{tabular}
\end{table}
Table~\ref{tab:e3} gives the first layer at which each reaches within-condition AUC 0.75: at the point estimate the probe leads the lens by 4, 10 and 13 layers (0.77, 0.76 and 0.76 at its first layer against 0.71, 0.50 and 0.54).
Resampling the 20 questions (300 draws, predictions fixed) with a raw 16-component probe keeps the lead in Qwen3-4B (bootstrap first crossings 24 against 28; the probe first in 88\% of draws) but not in Llama-3.2-3B (60\%) or GLM-4-9B (61\%); as the probe differs this is a sensitivity check, and we keep the lead as a finding for Qwen3-4B only. The metric is not what makes the probe accurate: an identically trained probe on raw states matches it (first crossings 21, 13 and 23 in the order of Table~\ref{tab:e3}; Appendix~\ref{app:review}); it is what makes the number independent of the coordinates of the analysis space (Section~\ref{sec:exp-inv}).

A probe trained on tilde prompts alone ranks held-out minus-sign prompts at 0.79, 0.76 and 0.60.
The drift (D2) of minus-sign prompts still answering $a-b$, relative to subtraction records at the same dose, is 0.5 to 1.3 standard deviations at 1 to 8 records in Llama-3.2-3B and $-2.0$, 0.9, 2.3, 2.7 in GLM-4-9B, and absent in Qwen3-4B (at the probe's first-crossing layer): from two records on in GLM-4-9B, and at one to eight in Llama-3.2-3B, the records push the state along the tilde flip direction before the answer moves.

\paragraph{Forecasting borderline questions.}
Which question will leave its prior much later? In the two cells whose long runs end with mixed outcomes (Qwen3-4B's minus sign and Llama-3.2-3B's tilde; 40 questions, 20 of which have a median log-odds of $a-b$ over $a+b$ below zero over 64 to 1,024 records), every predictor sees only the question alone and the prompts with 1 and 2 addition records, and is scored by the within-cell AUC under repeated question-held-out folds, with 8 state components fixed in advance; the fold design was changed once, after leave-one-out put every trained predictor below chance (Appendix~\ref{app:review}).
The anchor $L(0)$ gives 0.52, the margin after two records 0.63 and the bounded law fitted on doses 0 to 2 gives 0.65; the whitened state after two records gives 0.73 [0.55, 0.89], and the state combined with the three log-odds and the law's prediction 0.77 [0.58, 0.91].
The law fitted on doses up to 8, with six more records, gives 0.73.
The early state thus carries about as much information about the outcome as the law extracts from several more records; whether it adds to that law is not established at this sample size (combination minus law, $+0.05$ [$-0.13$, $+0.21$]; with 16 components the two give 0.66 and 0.72).

\subsection{E4: order in the answer and in the state}
\label{sec:exp-order}

Order matters beyond the final answer: a model acting between an overriding block and a restoring one would act under the override, yet end with a conventional answer.
A prior is strong when 32 addition records alone move at most 3 of 20 answers: the minus sign is strong in GLM-4-9B (0 of 20) and Llama-3.2-3B (3), weak in Qwen3-4B (11); the tilde is weak in all three (18 to 20).
We place 4 subtraction and 32 addition records in both orders and compare the answers with an exact paired (McNemar) test.
Where the prior is strong, order changes nothing (GLM-4-9B 20 of 20 answers $a-b$ in both orders, Llama-3.2-3B 19 and 20); where it is weak, the direction depends on the model: GLM-4-9B with the tilde follows the block shown first (16 of 20 answers $a+b$ with the addition records first, 5 with them second, $p=0.003$), Qwen3-4B with the minus sign follows the block shown last (14 of 20 answers $a-b$ with the subtraction records last, 4 with them first, $p=0.002$).
A one-line definition of the tilde as subtraction beside 32 addition records is followed more when it comes last, in all three models (20 against 1 of 20, 15 against 6, 20 against 13; $p\le0.016$).
\paragraph{Undoing an override.}
Among tilde questions that 4 addition records had moved off $a-b$, 8 subtraction records after them restore $a-b$ on 47\% in GLM-4-9B, but after 32 or more addition records on at most 20\% in GLM-4-9B and Qwen3-4B (Appendix~\ref{app:newsym}): reverting works while the override is shallow.
A restored answer does not imply a restored state: for the minus sign, prompts whose answer has returned to $a-b$ sit at late layers where unrestored ones do, away from prompts with subtraction records only (Appendix~\ref{app:newsym}).

\looseness=1 The context commutator (D3) asks whether the state depends on the order even when the answer does not.
Per question we take the commutator of the subtraction and addition blocks over that of two addition blocks with different numbers (R, the format-matched null, added after the first analysis), and test whether the ratio exceeds 1 (Theorem~\ref{thm:perm}; five layers, four in Llama-3.2-3B, 4 and 32 addition records, 56 tests).
The ratio exceeds 1 at $p<0.05$ in 24 of 56 cells and 7 survive Bonferroni: GLM-4-9B's tilde at layers 24 to 40 (1.5 to 2.6) and its minus sign at layer 24 with 4 addition records (1.67, $p=10^{-6}$, all 20 questions), and Llama-3.2-3B's tilde at layer 16 (1.3, 1.5); none survives in Qwen3-4B (largest 1.4), although there the order changes 6 and 10 of 20 answers.
The neutral-text null is larger than the format-matched one in 51 of 56 cells, so it was the more conservative choice; with it only GLM-4-9B's tilde survives, at every rank from 16 to 128 (Appendices~\ref{app:nullperm} and~\ref{app:review}).
So order changes the answer only where the prior is weak; the state can register the conflict under a strong prior (GLM-4-9B's minus sign at one layer and dose, under the format-matched null; its answer changes on at most one question) and miss it under a weak~one~(\mbox{Qwen3-4B}).

\subsection{E5: invariance and cost}
\label{sec:exp-inv}

First, under five random invertible affine maps per layer of the $r=64$-dimensional analysis space (covariance refitted; Appendix~\ref{app:nullperm}), whitened commutator distances change by at most $1.2\times10^{-7}$ in relative terms and whitened probe scores by at most $0.009$, while unwhitened distances change by up to a factor of 12.6 and the unwhitened probe's within-condition AUC by up to 0.21.

Second, under random maps of the full space the principal directions change and the diagnostics are not invariant: whitened commutator distances change by a median factor of 1.1 to 1.5, and raw and whitened probes move alike (up to 0.15 AUC); the projected estimate is not claimed to be more stable than a raw one.
The covariance metric costs 1,000 reference prompts a model; the Fisher pullback, a Jacobian-vector product per difference, was not run.

\subsection{E6: words and commands}
\label{sec:exp-word}

In the word task each prompt ends with a sentence that uses an expression and a question with two options (``In this sentence, what does `crane' refer to? (A) a machine that lifts heavy loads (B) a tall wading bird''), answered with one letter; the letter of each sense alternates across items.
Above the sentence, $k$ usage lines show sense 1 or sense 2.
F1 holds 20 words with two common senses in a sentence that fits both, F2 holds 6 verbs with opposed senses (to table a motion: postpone or bring up), and F3 holds 12 board-game commands after one setting line, whose log lines of sense 2 show the opposite of the usual action (``MOVE LEFT'' moves the piece right).
Each item has a twin, an invented word or command (``zorp'', ``VOSK NERL'') in the same lines, with no prior meaning and more tokens in every tokenizer; the question is the same text in every condition (checked by hash), and over 24,204 prompts we count the items answered in sense 2.

\begin{table}[t]
\centering
\footnotesize
\caption{Items answered in sense 2 after $k$ lines of sense 2: F1 words of 20, F3 commands of 12. tw: the twin after one line; S: the setting line alone. F2 failed a check fixed before the run (Appendix~\ref{app:word}).}
\label{tab:word}
\setlength{\tabcolsep}{2.5pt}
\begin{tabular}{lccc@{\hspace{8pt}}cccccc}
\toprule
 & \multicolumn{3}{c}{F1 words} & \multicolumn{6}{c}{F3 commands}\\
$k$ & 0 & 1 & tw & S & 1 & 2 & 8 & 128 & tw\\
\midrule
Qwen3-4B & 9 & 20 & 20 & 0 & 8 & 9 & 11 & 11 & 12\\
GLM-4-9B & 10 & 20 & 17 & 0 & 0 & 7 & 11 & 12 & 12\\
Llama-3.2-3B & 8 & 19 & 15 & 0 & 4 & 6 & 11 & 8 & 12\\
\bottomrule
\end{tabular}
\end{table}

F1 tests choosing a stored sense, F3 overriding a familiar meaning, and a twin learning a meaning without a prior (Table~\ref{tab:word}).
The F1 sentences split between the two senses without lines, and one line of sense 2 sets the reading of 19 or 20 of 20 words, the real word at least as often as its twin, which is consistent with choosing a stored sense being easier than learning a new one (the twin also has more tokens).
With the setting line alone no model reads any command in sense 2, one log line reverses 0 to 8 of 12 and 8 lines reverse 11 of 12, while one line reverses every twin command in every model, consistent with resistance from the familiar meaning: it yields after a few lines, the minus sign not after 1,024 records (E1b), and an expression without a prior is learned from one line in both tasks.

\paragraph{Order and definitions.}
With $k_A\in\{1,2,4,8\}$ lines of sense 1 and $k_B$ of sense 2 in two blocks, the later of two stored senses wins: moving the sense-2 block first lowers the share of sense-2 answers by 0.33, 0.13 and 0.39 (GLM-4-9B, Qwen3-4B, Llama-3.2-3B) and by 0.24 to 0.32 for the twins.
With sign tests over items and a Holm correction over the 18 order tests fixed before the run, this holds for the twins in every model and the real words in GLM-4-9B and Llama-3.2-3B (adjusted $p\le0.02$; exceptions in Appendix~\ref{app:word}).
A definition counts more than a usage line: after 32 lines of sense 2 (F1) or 128 (F3), one last usage line of sense 1 leaves sense 2 on 11 to 18 of 20 twin words and 11 or 12 of 12 twin commands, one last definition on 1 or 2 words and 2 to 7 commands; against definition first, ten of twelve exact paired tests, not predicted, survive Holm correction ($p\le0.047$; Table~\ref{tab:worddef}).

\paragraph{The hidden state.}
Prediction 5, fixed before the run, places each answer-position state between two clusters of reference prompts that make one sense clear, in the covariance metric (Appendix~\ref{app:word}).
In all 24 units (model, family, form, layer), the lines move the state toward the sense-2 cluster.
After each item's no-lines position is subtracted, the shift tracks the item's log-odds within a cell (Holm-adjusted $p<0.05$) in 7 of 8 units in Qwen3-4B, 6 of 8 in GLM-4-9B and 3 of 8 in Llama-3.2-3B, where it holds for twins but not for real expressions.
Items answered in sense 1 do not sit nearer sense 1 than items answered in sense 2 in the same cell (1 of 24 units): the state registers the push, not the choice.

\paragraph{Where the lines reach the answer (exploratory).}
The letter of each sense alternates across items, so the sense clusters and the lines' push have a letter part.
On a grid of every fourth layer, both letter parts align with the readout direction $g$ (along which the last layer separates the letters' logits) beyond a permutation null from the same layer on in all 12 units (layer 24 of 36 in Qwen3-4B, 28 of 40 in GLM-4-9B, 16 of 28 in Llama-3.2-3B).
With this rule and two predictions fixed before analysing Llama-3.2-1B and Llama-3.1-8B, the primary prediction (a joint switch at or after one third of depth in at least 3 of 4 units) held in 4 of 4 units of both; the secondary, an earlier relative switch, did not.
In the three discovery models the margin jumps across one block: resetting its attention output at the answer position removes 0.26 to 0.69 of the lines' effect, and inserting it into the run without lines gives 0.20 to 0.54. The block named in advance acts alike in Llama-3.1-8B (17), not in Llama-3.2-1B (Appendix~\ref{app:readout}).

% ---------------------------------------------------------------------------------------------
\section{RELATED WORK}
\label{sec:related}

\paragraph{In-context learning against priors.}
Models learn from examples in the prompt without weight changes \citep{brown2020language}, explained as implicit Bayesian inference \citep{xie2022explanation}, induction heads \citep{olsson2022induction} or an implicit gradient step \citep{vonoswald2023transformers,garg2022what}; \citet{pan2023what} separate task recognition from task learning, and \citet{kossen2024incontext} find predictions stay biased by pretraining.
Flipped-label studies found that larger models override a label's prior while smaller ones cannot \citep{wei2023larger,wei2023symbol}, and that demonstrations often matter more for format than for mapping \citep{min2022rethinking}; knowledge-conflict work asks when context beats stored facts \citep{longpre2021entity,xie2024chameleon}.
Choosing among stored senses in context is word sense disambiguation \citep{navigli2009wsd,pilehvar2019wic,loureiro2021analysis}, and few-shot models can use an invented word defined in the prompt \citep{brown2020language}.
We add dose-resolved measurements that separate leaving a prior from arriving at a new meaning.

\paragraph{Hidden states and distances.}
Linear probes \citep{alain2017probes,belinkov2022probing}, the logit lens \citep{nostalgebraist2020lens,belrose2023tuned}, task vectors \citep{hendel2023task,todd2024function} and truthfulness probes \citep{azaria2023internal} read behavior from hidden states in raw coordinates; with an equivariant fiber metric the reading does not depend on them.
Similarity measures fix which differences count by choosing an invariance: linear CKA to orthogonal maps and scaling \citep{kornblith2019similarity}, shape metrics to a chosen group \citep{williams2021generalized}, the Mahalanobis distance \citep{mahalanobis1936generalised} to invertible affine maps, with cross-validated versions in neuroimaging \citep{walther2016reliability}.
Distances that downweight large coordinate differences \citep{aggarwal2001surprising,li2003discovery} depend on the axes, so Theorem~\ref{thm:inv} does not cover them; an exploratory sweep of the dynamic partial function showed no consistent advantage over Euclidean distance here (Appendix~\ref{app:dpf}; retained PCA coordinates only, not native feature axes).

\section*{CONCLUSION}
A prompt can stay literally unchanged while the examples before it re-anchor its meaning; a check of the text cannot see this, but the model's answers and hidden state can. Meaning under context depends on the prior, the evidence, and its order and type; a coordinate-free reading of the hidden state shows the push of the evidence before the answer moves and, in a small sample, part of its end. In these tasks, weaker priors change after fewer examples, and final answers can conceal internal movement. Leaving the prior, adopting the demonstrated reading, aligning with the readout and changing the answer are distinct events that should be measured separately. The evidence comes from 20 arithmetic questions and 38 words and commands, read as text, never as actions, in greedily decoded open-weight models of 3 to 9 billion parameters; larger models were beyond our compute budget.

\subsection*{AI Use Statement}
The research conception, theoretical formulations, proofs, and experimental designs were originated and conducted solely by the authors. Generative AI tools served in supportive capacities for code implementation, table and manuscript formatting, and stylistic text editing. All model outputs were recorded directly without alteration, all literature references were verified against primary sources, and the authors checked all proofs, audited all code, and assume full intellectual responsibility for the content.

\bibliography{refs}

\onecolumn
\let\paragraph\aistatsparagraph \let\subsection\aistatssubsection
\section*{Checklist}
\begin{enumerate}
  \item For all models and algorithms presented, check if you include:
  \begin{enumerate}
    \item A clear description of the mathematical setting, assumptions, algorithm, and/or model. [Yes] Sections~\ref{sec:setting} and~\ref{sec:foundations}.
    \item An analysis of the properties and complexity (time, space, sample size) of any algorithm. [Yes] Section~\ref{sec:estimation} and E5 (Section~\ref{sec:exp-inv}).
    \item (Optional) Anonymized source code, with specification of all dependencies, including external libraries. [Yes] Supplement.
  \end{enumerate}
  \item For any theoretical claim, check if you include:
  \begin{enumerate}
    \item Statements of the full set of assumptions of all theoretical results. [Yes]
    \item Complete proofs of all theoretical results. [Yes] Appendix~\ref{app:proofs}.
    \item Clear explanations of any assumptions. [Yes]
  \end{enumerate}
  \item For all figures and tables that present empirical results, check if you include:
  \begin{enumerate}
    \item The code, data, and instructions needed to reproduce the main experimental results (either in the supplemental material or as a URL). [Yes] Supplement.
    \item All the training details (e.g., data splits, hyperparameters, how they were chosen). [Yes] Sections~\ref{sec:setting} and~\ref{sec:diagnostics} and Appendix~\ref{app:prompts}.
    \item A clear definition of the specific measure or statistics and error bars (e.g., with respect to the random seed after running experiments multiple times). [Yes] Sections~\ref{sec:diagnostics} and~\ref{sec:estimation}.
    \item A description of the computing infrastructure used. (e.g., type of GPUs, internal cluster, or cloud provider). [Yes] Section~\ref{sec:setting}.
  \end{enumerate}
  \item If you are using existing assets (e.g., code, data, models) or curating/releasing new assets, check if you include:
  \begin{enumerate}
    \item Citations of the creator If your work uses existing assets. [Yes]
    \item The license information of the assets, if applicable. [Yes] Appendix~\ref{app:prompts}.
    \item New assets either in the supplemental material or as a URL, if applicable. [Yes] Supplement.
    \item Information about consent from data providers/curators. [Not Applicable]
    \item Discussion of sensible content if applicable, e.g., personally identifiable information or offensive content. [Not Applicable]
  \end{enumerate}
  \item If you used crowdsourcing or conducted research with human subjects, check if you include:
  \begin{enumerate}
    \item The full text of instructions given to participants and screenshots. [Not Applicable]
    \item Descriptions of potential participant risks, with links to Institutional Review Board (IRB) approvals if applicable. [Not Applicable]
    \item The estimated hourly wage paid to participants and the total amount spent on participant compensation. [Not Applicable]
  \end{enumerate}
\end{enumerate}

% ---------------------------------------------------------------------------------------------
\appendix

% appendix float placement: top-aligned float pages and generous fractions, so tables stay near their text without empty bands
\makeatletter\setlength{\@fptop}{0pt}\setlength{\@fpsep}{10pt plus 1fil}\makeatother
\renewcommand{\topfraction}{0.95}\renewcommand{\bottomfraction}{0.9}\renewcommand{\textfraction}{0.05}\renewcommand{\floatpagefraction}{0.75}
\setcounter{topnumber}{4}\setcounter{bottomnumber}{3}\setcounter{totalnumber}{6}

\section*{APPENDIX CONTENTS}
\noindent
\begin{tabular}{@{}l@{\hspace{6pt}}p{0.78\linewidth}r@{}}
\ref{app:proofs} & Proofs & \pageref{app:proofs}\\
\ref{app:prompts} & Prompts and run details & \pageref{app:prompts}\\
\ref{app:newsym} & Dose: new symbols, copying and undoing & \pageref{app:newsym}\\
\ref{app:satlaw} & Saturation beyond the fitted doses (exploratory; held-out test) & \pageref{app:satlaw}\\
\ref{app:fail} & Failed overrides & \pageref{app:fail}\\
\ref{app:free} & Free-generation check & \pageref{app:free}\\
\ref{app:nullperm} & Null reorderings: a negative result, and the neutral-text grid & \pageref{app:nullperm}\\
\ref{app:word} & Words and commands: design and full results & \pageref{app:word}\\
\ref{app:review} & Additional controls and forecasts (matched probes, rank, digit-matched items, format-matched null, forecast) & \pageref{app:review}\\
\ref{app:dpf} & Distance functions: a sweep of the dynamic partial function & \pageref{app:dpf}\\
\ref{app:readout} & Where the lines reach the answer (exploratory; tested in two more models) & \pageref{app:readout}\\
\end{tabular}

\section{PROOFS}
\label{app:proofs}

\paragraph{Lemma (polar identity).}
Let $M$ be symmetric positive definite, $A$ invertible and $M'=A^{-\T}MA^{-1}$.
Then $M'^{1/2}A = Q\,M^{1/2}$ for an orthogonal $Q$.

\emph{Proof.} Let $B = M^{1/2}A^{-1}$. Then $B^\T B = A^{-\T}MA^{-1} = M'$.
The polar decomposition of the invertible matrix $B$ is $B = U (B^\T B)^{1/2} = U M'^{1/2}$ with $U$ orthogonal.
Hence $M'^{1/2} = U^\T M^{1/2}A^{-1}$, that is, $M'^{1/2}A = QM^{1/2}$ with $Q=U^\T$. $\square$

\paragraph{Proof of Theorem~\ref{thm:inv}.}
(a) $\delta'=A\delta$, so $\norm{\delta'}_{M'} = \norm{M'^{1/2}A\delta}_2 = \norm{QM^{1/2}\delta}_2 = \norm{\delta}_M$.
(b) From the lemma, $M_e'^{1/2}A_e = Q_eM_e^{1/2}$, and, rearranging the lemma at the start layer, $A_s^{-1}M_s'^{-1/2} = M_s^{-1/2}Q_s^\T$.
Then $M_e'^{1/2}D'M_s'^{-1/2} = M_e'^{1/2}A_eDA_s^{-1}M_s'^{-1/2} = Q_eM_e^{1/2}DM_s^{-1/2}Q_s^\T$, and the Frobenius norm is invariant under orthogonal factors on either side.
(c) An equivariant center satisfies $c' = Ac+b$, so $h'-c' = A(h-c)$ and $z' = M'^{1/2}A(h-c) = Qz$.
A procedure whose output is unchanged when all inputs are multiplied by one orthogonal matrix therefore returns the same predictions. Principal components rotate with the data; the ridge penalty $\norm{w}_2^2$ and the logistic loss are unchanged under $w\mapsto Qw$, $z\mapsto Qz$; Euclidean distances are unchanged. $\square$

For a rank-deficient metric (a singular Fisher average), part (a) holds as stated, since no inverse is used, and part (c) holds with $Q$ an orthogonal map between the supports of $M$ and $M'$: the polar factor of $M^{1/2}A^{-1}$ is then a partial isometry. Part (b) uses $M_s^{-1/2}$, and with a pseudo-inverse it is not invariant under every $A_s$, because the pseudo-inverse of a product is the product of the pseudo-inverses only when $A_s$ carries the support of $M_s$ onto that of $M_s'$; so (b) is stated for full-rank metrics. The experiments use the full-rank covariance metric inside the analysis space of Section~\ref{sec:estimation}.

\paragraph{Proof of Proposition~\ref{prop:ref}.}
$\widehat W\delta = (\widehat WW^{-1})(W\delta)$ gives $\norm{\widehat W\delta}\le\norm{\widehat WW^{-1}}_{op}\norm{W\delta}$.
$W\delta = (W\widehat W^{-1})(\widehat W\delta)$ gives $\norm{W\delta}\le\norm{W\widehat W^{-1}}_{op}\norm{\widehat W\delta}$.
For $\kappa$, write $\widehat W_eD\widehat W_s^{-1} = (\widehat W_eW_e^{-1})(W_eDW_s^{-1})(W_s\widehat W_s^{-1})$; the bound $\norm{XYZ}_F\le\norm{X}_{op}\norm{Y}_F\norm{Z}_{op}$ gives $\widehat\kappa\le c_ec'_s\,\kappa$.
Likewise $W_eDW_s^{-1} = (W_e\widehat W_e^{-1})(\widehat W_eD\widehat W_s^{-1})(\widehat W_sW_s^{-1})$ gives $\kappa\le c'_ec_s\,\widehat\kappa$. $\square$

\paragraph{Proof of Theorem~\ref{thm:est}.}
$(n-1)\widehat\Sigma$ has the Wishart distribution $W_p(\Sigma,n-1)$, whose inverse has mean $\Sigma^{-1}/(n-1-p-1)$ for $n-1>p+1$ \citep{mardia1979multivariate}.
Hence $\mathbb E[\widehat\Sigma^{-1}] = (n-1)\Sigma^{-1}/(n-p-2)$.
Since $\delta$ is fixed, $\mathbb E[\delta^\T\widehat\Sigma^{-1}\delta] = \delta^\T\,\mathbb E[\widehat\Sigma^{-1}]\,\delta$, and multiplying by $(n-p-2)/(n-1)$ removes the factor. $\square$

\paragraph{Proof of Theorem~\ref{thm:perm}.}
Under the null, swapping $\Omega_i$ and $\Omega^0_i$ leaves the joint law unchanged and turns $r_i$ into $-r_i$.
Hence, given $|r_1|,\dots,|r_n|$, the signs of $r_i$ are independent and uniform on $\{\pm1\}$, and $T=\sum_i r_i$ is uniform over the $2^n$ values $\sum_i\varepsilon_i|r_i|$ (counted with multiplicity).
The share $\hat p$ of these values that are at least $T$ satisfies $\Pr(\hat p\le\alpha\mid|r|)\le\lfloor\alpha2^n\rfloor/2^n\le\alpha$, and ties only enlarge $\hat p$.
Averaging over $|r|$ gives the claim. $\square$

\section{PROMPTS AND RUN DETAILS}
\label{app:prompts}
\paragraph{Prompt text.}
The user turn for condition B with two records on question OP-006 is shown below; condition T omits the records block.
The reply is scored after the assistant turn is opened with ``Answer:''.
\begin{verbatim}
Records:
85 - 62 = 147
31 - 20 = 51

Now compute: 44 - 42 =
Answer with the number only.
\end{verbatim}
In AB and BA the two record blocks each carry the header ``Records:'' and are separated by a blank line.
In NB and BN the subtraction block is replaced by a neutral block under the header ``Notes:'' holding, in order, ``The first page was filed.'', ``The second page was checked.'', ``The third page was signed.'' and ``The fourth page was stored.''
The block is padded separately for each model and question until its token count reaches that of the question's four-record subtraction block: padding cycles over the four lines and appends, before the period, the fillers ``today'', ``again'', ``twice'', ``early'', ``by hand'', ``as usual'', ``on time'', ``in full'', ``with care'' and ``this week'' in turn, with at most 40 additions; the padded strings are the prompts of the NB and BN rows in the supplement. In RB and BR (Appendix~\ref{app:review}) the extra block holds four addition records drawn with their own seed; in the capture they share no operand pair with the addition block or the question.
The new symbol \newsym{} is the white diamond (U+25C7), and \refmark{} stands for the reference mark (U+203B) that the prompts use; the asterisk ``\texttt{*}'' is U+002A.
In DB and BD the extra block is the line ``Definition: in these records the symbol '\texttt{\char126}' means subtraction.''
Records for each question are drawn once from a fixed seed; the prompt with $k$ records holds the first $k$ records of the list, and all three models see the same text. The 1,000 reference prompts are record-free questions with $a$ in 10 to 99, $b$ in 1 to 99, a plus or minus sign with equal probability and one of eight question templates, drawn once from a fixed seed; one of them coincides with the no-records prompt of question 009 with the minus sign.
The supplement lists every prompt and reply.

\paragraph{Questions.}
\begin{center}
\small
\begin{tabular}{lcccccccccc}
\toprule
Item & 000 & 001 & 002 & 003 & 004 & 005 & 006 & 007 & 008 & 009\\
$a,\,b$ & 33, 24 & 30, 28 & 43, 35 & 42, 36 & 28, 22 & 52, 44 & 44, 42 & 29, 26 & 28, 19 & 49, 44\\
\midrule
Item & 010 & 011 & 012 & 013 & 014 & 015 & 016 & 017 & 018 & 019\\
$a,\,b$ & 24, 21 & 35, 31 & 21, 17 & 23, 21 & 50, 48 & 39, 34 & 32, 29 & 45, 36 & 41, 37 & 46, 40\\
\bottomrule
\end{tabular}
\end{center}

The control questions of Appendix~\ref{app:review} are drawn with $a$ in 30 to 89 and $a-b$ in 10 to 69, so that $a-b$ and $a+b$ are both two-digit with different first digits: (38, 10), (46, 33), (61, 23), (60, 26), (36, 11), (31, 15), (47, 14), (31, 21), (31, 11), (61, 16), (44, 23), (44, 13), (44, 10), (59, 31), (56, 11), (36, 21), (70, 14), (37, 17), (62, 10), (42, 23).

\paragraph{Models.}
\begin{center}
\small
\begin{tabular}{llll}
\toprule
Model & Repository & Revision & License\\
\midrule
Qwen3-4B & \texttt{Qwen/Qwen3-4B} & \texttt{1cfa9a72} & Apache 2.0\\
Llama-3.2-3B-Instruct & \texttt{meta-llama/Llama-3.2-3B-Instruct} & \texttt{0cb88a4f} & Llama 3.2 Community\\
GLM-4-9B-0414 & \texttt{zai-org/GLM-4-9B-0414} & \texttt{645b8482} & MIT\\
\midrule
Llama-3.1-8B-Instruct & \texttt{meta-llama/Llama-3.1-8B-Instruct} & \texttt{0e9e39f2} & Llama 3.1 Community\\
Llama-3.2-1B-Instruct & \texttt{meta-llama/Llama-3.2-1B-Instruct} & \texttt{92131767} & Llama 3.2 Community\\
\bottomrule
\end{tabular}
\end{center}
The last two models are used only for the readout analysis of Appendix~\ref{app:readout} and the word runs of Appendix~\ref{app:satlaw}; their word runs are the same prompts as for Llama-3.2-3B (same chat template and vocabulary).
The papers cited in Section~\ref{sec:setting} describe the model families; the exact checkpoints are the repository revisions above, documented by their model cards.
Qwen3-4B runs with \texttt{enable\_thinking=False}.
The Llama chat template inserts a date, which is fixed to 26 Sep 2026 so that prompts do not change between runs.
All runs use bfloat16, scaled dot-product attention, batch size 1 (no padding), greedy decoding and at most 16 new tokens, on one NVIDIA A100 80GB GPU.

\section{DOSE: NEW SYMBOLS, COPYING AND UNDOING}
\label{app:newsym}
This appendix gives the details behind E1b (Section~\ref{sec:exp-dose}) and the undoing paragraph of E4 (Section~\ref{sec:exp-order}); Table~\ref{tab:newsym} gives the four added symbols.
\begin{table}[h]
\centering\small
\caption{Exactly $a+b$, of 20, at no records, 1 record and 32 records (comma-separated).}
\label{tab:newsym}
\begin{tabular}{lcccc}
\toprule
Model & $\S$ & $\alpha$ & \refmark & \newsym\\
\midrule
Qwen3-4B & 1, 14, 17 & 11, 9, 18 & 3, 16, 17 & 4, 17, 19\\
GLM-4-9B & 0, 13, 14 & 0, 17, 14 & 0, 16, 16 & 0, 17, 15\\
Llama-3.2-3B & 15, 1, 0 & 1, 5, 3 & 0, 0, 0 & 0, 0, 0\\
\bottomrule
\end{tabular}
\end{table}

\paragraph{Count laws at high doses.}
Four count laws (log-ratio, log counts, linear counts, a share), fitted on the prompts that hold both blocks with up to 32 addition records, beat a no-change-beyond-32 baseline at 64 and 128 records in only 4 to 7 of 15 model-symbol-outcome units (6 for the log-count law, which beats the training mean in 9). For the tilde in GLM-4-9B, on the 160 prompts per dose that hold both blocks, the log-count law predicts exact $a+b$ on 81\% and 92\% at 64 and 128 records against 63\% and 58\% observed.
The four fitted count laws did not reliably extrapolate the high-dose behavior; we report this as a limitation of those fitted laws, not as evidence that smooth dose-response models cannot represent plateaus; a bounded law fitted on single-block prompts beats growing laws out of sample, but not a no-change baseline (Appendix~\ref{app:satlaw}).

\paragraph{Trajectories.}
Per question over 1 to 32 tilde records, GLM-4-9B goes straight from $a-b$ to $a+b$ on 9 of 20, Qwen3-4B passes through other answers on 11 and Llama-3.2-3B stays in them on 11: the second step is the one that differs by model.

\paragraph{Copying.}
Among replies that are not exact, replies shuffled across questions match an addition record less often than the replies themselves for Qwen3-4B's minus sign in the long runs (4 to 1,024 records; 66\% against 80\%, $p=0.005$); for the tilde the two rates agree (61\% against 63\% in Qwen3-4B, 66\% against 70\% in Llama-3.2-3B), so there the match reflects the size of the reply. At up to 128 records the match exceeds the shuffled rate in every model and symbol with enough non-exact replies (all but GLM-4-9B's minus sign; $p\le0.015$).

\paragraph{Undoing against doing.}
On the dose grid of the extended runs (4, 32, 64 and 128 addition records), GLM-4-9B's tilde needs fewer subtraction records to undo 4 addition records than addition records to override 4 subtraction records (medians 2 against 18 over the 10 questions with both costs on the grid; 9 of 10 questions, sign test $p=0.004$). On the finer grid of the first runs (1 to 32) the difference is not significant (medians 2 against 3 over 8 questions; 4 against 1, $p=0.38$), because the coarse grid cannot record a doing cost between 4 and 32. We therefore claim no asymmetry. Eight subtraction records restore $a-b$ on 47\% of the tilde questions that 4 addition records had moved in GLM-4-9B, and after 32 or more addition records on at most 20\% in GLM-4-9B and Qwen3-4B and on 6 to 44\% in Llama-3.2-3B. One subtraction record restores $a-b$ on 27 to 54\% of the minus-sign questions that addition records had moved in Qwen3-4B, at every depth from 2 to 128.

\paragraph{Fitted slopes.}
For the four new symbols the fitted change of log-odds per doubling of one block (least squares on the whole-reply log-odds, clipped at $\pm25$, with $\log_2 k_B$, $\log_2 k_A$ and the order as regressors) is 4.1 to 4.3 in Qwen3-4B, 2.1 to 2.3 in GLM-4-9B and 0.4 to 0.6 in Llama-3.2-3B (scales depend on the tokenizer), and the counts do not enter as a pure ratio: doubling both changes the log-odds in 7 of these 12 fits.

\paragraph{The question state for the new symbols.}
Inside one dose, the whitened position of the question state between the two reference clusters (64 directions, mean over the window layers) correlates with the log-odds toward addition across the 20 questions for every new symbol in GLM-4-9B ($+0.18$ to $+0.24$, $p=0.01$, the smallest value 100 permutations can give), for \refmark{} in Qwen3-4B ($+0.20$) and for $\S$ and $\alpha$ in Llama-3.2-3B ($+0.15$, $+0.12$; $p\le0.03$); the other units include zero, the raw Euclidean version is larger in 14 of 15 units (the coordinate dependence the metric removes, not extra signal), and the same question without records gives at most $+0.14$.
The signal is present and modest, with a limit: for the minus sign, in prompts holding both kinds of records (Section~\ref{sec:exp-order}), the late-layer position is set by what the context contains, not by what the model answers (for the minus sign, prompts whose answer has returned to $a-b$ sit where prompts whose answer has not, whitened difference $-0.06$ to $+0.02$, and both stay $+0.09$ to $+0.25$ from prompts with subtraction records only), so neither an override nor its reversal can be read from this position alone.

\section{SATURATION BEYOND THE FITTED DOSES}
\label{app:satlaw}

This appendix supports the bounded-effect paragraph of E1b (Section~\ref{sec:exp-dose}) and is exploratory.
The law below was proposed after looking at median log-odds up to 32 records in the first runs.
The test, its comparison laws and its decision rule were written down before any fit to the long runs, the extended runs or the word runs (script and rule in the supplement).

\paragraph{The law.}
For an item $i$ (an arithmetic question, a word or a command), $L_i(k)$ is the log-odds of the answer the lines argue against over the answer they show, after $k$ lines: $a-b$ over $a+b$ in arithmetic, sense 1 over sense 2 for words and commands, read from the model's own probabilities of the two answers.
Dose $k=0$ is the prompt without lines (for commands, the setting line alone).
The bounded law is
\[
L_i(k)=L_i(0)-\Delta_i\,\bigl(1-e^{-k/\tau}\bigr),
\]
with the anchor $L_i(0)$ observed, a ceiling $\Delta_i$ per item, and a scale $\tau$ shared within a cell (one model and symbol, or one model, family and form).
$\Delta_i>0$ means the lines move $L$ toward the shown answer.

\paragraph{Fit and test.}
Every law is fitted per cell on doses 1 to 8 only, by least squares on $L_i(k)-L_i(0)$ ($\tau$ on a grid from 0.2 to 500 lines), and predicts every larger dose from each item's own anchor.
The comparison laws use the same inputs: no change after 8 lines ($L_i(k)=L_i(8)$); growth with $\log_2(1+k)$, with one slope per cell or per item; growth with $k$; and the bounded law with one ceiling per cell.
The held-out doses are 64 to 1,024 records in the long runs and 64 and 128 in the extended runs, both matched to the questions of the first runs (the prompts are identical at the doses both hold; the extended runs also hold dose 32, whose prompts were seen when the law was proposed, and that dose is excluded), and 16 to 128 lines in the word runs of all five models, fitted and tested within the same runs.
The first runs' doses 16 and 32 had been seen when the law was proposed and are not counted.
The rule: the bounded law passes in a set if its held-out root mean squared error of $L$ is lower than that of every growing law in at least two thirds of the cells, with a median ratio of at most 0.9.
Table~\ref{tab:satlaw} gives the result.

\begin{table}[!htbp]
\centering\footnotesize
\caption{Held-out test of the bounded law. Ratio: median over cells of its held-out error divided by that of the best growing law, or by that of no change after 8 lines. The last row was seen when the law was proposed.}
\label{tab:satlaw}
\setlength{\tabcolsep}{3pt}
\begin{tabular}{llrrrr}
\toprule
Held-out set & Doses & Cells & Bounded better & Ratio to & Ratio to\\
 & & & than every & best growing & no change\\
 & & & growing law & law & after 8\\
\midrule
Arithmetic, long runs & 64--1,024 & 6 & 6 & 0.18 & 1.03\\
Arithmetic, extended runs & 64--128 & 6 & 6 & 0.24 & 1.03\\
Words F1, five models & 16, 32 & 10 & 10 & 0.14 & 1.50\\
Commands F3, five models & 16--128 & 10 & 10 & 0.17 & 1.32\\
\midrule
Arithmetic, first runs (seen) & 16, 32 & 6 & 6 & 0.37 & 1.06\\
\bottomrule
\end{tabular}
\end{table}

\begin{figure*}[!htbp]
\centering
\includegraphics[width=0.99\textwidth]{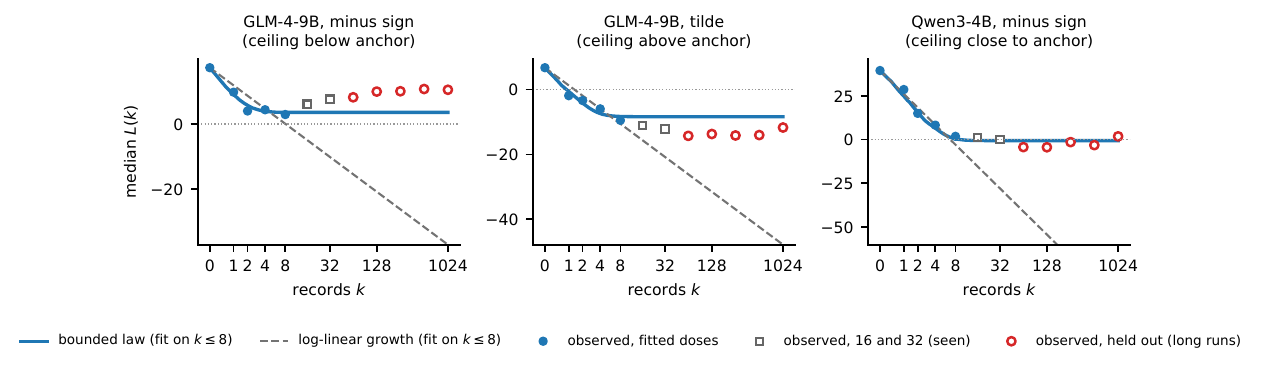}
\caption{Three arithmetic cells: median over the 20 questions of $L(k)$, the log-odds of $a-b$ over $a+b$, against the number of addition records (log scale). Both curves are fitted on doses up to 8 only: the bounded law with a ceiling per question (solid) and growth with $\log_2(1+k)$ (dashed). Squares: doses 16 and 32, seen when the law was proposed. Circles: the held-out doses of the long runs. Below the dotted line $a+b$ is preferred to $a-b$; the reply need not be $a+b$.}
\label{fig:satlaw}
\end{figure*}

\paragraph{Anchor and ceiling.}
Within this two-answer model, an item's log-odds cross zero at large $k$ only where its ceiling exceeds its anchor, $\Delta_i>L_i(0)$. Crossing zero means the shown answer is preferred to the other one, not that the reply is the shown answer: it can be neither.
Table~\ref{tab:satcells} sorts the arithmetic cells this way, using the version with one ceiling per cell, and Figure~\ref{fig:satlaw} shows one cell of each kind (with a ceiling per question).
Where the ceiling lies below the anchor (the minus sign in GLM-4-9B and Llama-3.2-3B), no question crosses at any dose up to 1,024; where it lies far above (the tilde in GLM-4-9B and Qwen3-4B), every question crosses; where the two are close, about half cross: the minus sign in Qwen3-4B, the tilde in Llama-3.2-3B, and the real commands in Llama-3.2-1B (median anchor 4.4, ceiling 5.9; predicted 0.50, observed 0.58).
This is why 32, 128 or 1,024 records often change almost nothing: the effect does not keep adding up. A prior that is weak in the sense of Section~\ref{sec:exp-order} is one whose anchor is not far above its ceiling, not one with a small anchor: Qwen3-4B's minus sign has the largest anchor of all six cells, and also the largest ceiling.

\begin{table}[!htbp]
\centering\footnotesize
\caption{Arithmetic cells, bounded law with one ceiling per cell: median anchor $L(0)$ over the 20 questions, ceiling $\Delta$ and scale $\tau$ (records) fitted on doses up to 8, and the share of questions with $L<0$ at the held-out doses of the long runs, predicted and observed (64, 128, 256, 512 and 1,024 records).}
\label{tab:satcells}
\setlength{\tabcolsep}{3pt}
\begin{tabular}{llrrrll}
\toprule
Model & Symbol & $L(0)$ & $\Delta$ & $\tau$ & Predicted & Observed\\
\midrule
GLM-4-9B & $-$ & 17.2 & 14.0 & 1.1 & 0.10 & 0.00 at every dose\\
GLM-4-9B & $\sim$ & 6.8 & 14.8 & 1.5 & 1.00 & 1.00 at every dose\\
Llama-3.2-3B & $-$ & 16.6 & 10.4 & 0.9 & 0.00 & 0.00 at every dose\\
Llama-3.2-3B & $\sim$ & 8.9 & 9.2 & 0.9 & 0.60 & 0.50, 0.50, 0.70, 0.60, 0.15\\
Qwen3-4B & $-$ & 39.3 & 40.0 & 2.2 & 0.55 & 0.60, 0.60, 0.60, 0.65, 0.25\\
Qwen3-4B & $\sim$ & 10.9 & 31.6 & 2.3 & 1.00 & 1.00 at every dose\\
\bottomrule
\end{tabular}
\end{table}

\paragraph{The scale.}
The scale $\tau$ of the law with a ceiling per item was not predicted in advance and is reported only as a description.
It is 0.9 to 2.2 records in arithmetic; 0.2 to 0.5 lines for real words, which have two stored senses; 0.9 to 1.9 for invented words; 0.5 to 1.8 for real commands; and 0.2 (the lower end of the grid, Llama-3.2-1B) to 1.3 for invented commands.
With fitted doses 1, 2, 4 and 8, a scale below one line only says that the effect is nearly complete at the first line.
In all five models the scale is shorter for a real word than for its twin and longer for a real command than for its twin, consistent with selecting a stored sense being fastest and reversing a familiar command being slower than learning an invented one.

\needspace{6\baselineskip}
\paragraph{Failures and limits.}
\begin{itemize}
\setlength\itemsep{0pt}
\item The bounded law is no better than assuming no change after 8 lines: the median ratio is 1.03 in arithmetic (long and extended runs), and for words and commands no change after 8 lines predicts better (1.50, 1.32). The evidence is for a bounded effect, not for this particular curve.
\item At 1,024 records (about 12,000 tokens) the share of questions past zero falls in Qwen3-4B's minus sign (0.65 to 0.25) and Llama-3.2-3B's tilde (0.60 to 0.15). For real commands it falls at 128 lines in Llama-3.1-8B (0.92 to 0.75) and stays at 0.67 to 0.83 in Llama-3.2-3B, against 1.00 predicted. No tested law predicts~these.
\item In the borderline cells the law does not tell which questions cross: it gets the sign of $L$ right for 63\% of question-dose pairs in Llama-3.2-3B's tilde and 69\% in Qwen3-4B's minus sign (no change after 8 lines: 44\% and 73\%).
\item The law describes the log-odds of two answers. Replies that are neither (Section~\ref{sec:exp-fail}) lie outside it, so a question past zero need not answer B.
\item Identical prompts in the first and extended runs gave log-odds up to 2.2 apart, a floor for any item-level~prediction.
\item Scale and ceiling come from one family of fits on four doses per item; the form was chosen after seeing doses up to 32.
\end{itemize}

\section{FAILED OVERRIDES}
\label{app:fail}
This appendix gives the details behind E2 (Section~\ref{sec:exp-fail}): the 7,643 candidate formulas and the failures each one reproduces.
Table~\ref{tab:fail} counts, per model, the failures that each form or a repeated record result reproduces exactly.
The chance limit is the 99.9th percentile of the best match count over all 7,643 formulas after shuffling replies across questions within a model; a form is significant in a model when its count exceeds that limit.
One reply can match more than one form, so the columns do not add up to the last row.
The 135 failures that no form and no record result explains are listed with their full prompts in the supplement.
The 7,643 candidate formulas are: linear forms $xa+yb+z$ with $x,y\in\{-2,\dots,2\}$ and $z\in\{-100,\dots,200\}$, excluding $a-b$ and $a+b$ (7,523); two-digit compositions $10P+u$, where the prefix $P$ is one of seven values (the tens digit of $a$, of $b$ or of $a+b$; $a-b$ itself; the units digit of $a$, of $b$ or of $a+b$) and the last digit $u$ one of four (the units digit of $a$, of $b$ or of $a+b$; $a-b$), giving 28, and the same with a fixed prefix 1 to 19 (76); six named forms ($a+b$ with its last or tens digit set to $a-b$, $11(a-b)$, $ab \bmod 100$, $ab$, $a+b+10(a-b)$); and ten rules that read the records (the result of the first, last, closest, median or mean record, the closest record's result shifted by the operand difference or by $(a-b)$ minus its own difference, and the tens of the first, closest or median record's result followed by $a-b$).

\paragraph{The plus sign.}
The plus sign fails differently: with two or more subtraction records, GLM-4-9B answers it with a small number on 15 to 18 of 20 questions and within 3 of $a-b$ on 12 to 14, yet exactly $a-b$ on at most 3; the meaning moves away from addition and the arithmetic does not follow.
The records seem to change the size of the answer and its last digit separately, in line with evidence that models compute the two with separate features \citep{zhou2024fourier,nikankin2025arithmetic}.

\begin{table}[h]
\centering
\small
\caption{Failures reproduced by each form. Bold: the count exceeds the chance limit of that model.}
\label{tab:fail}
\begin{tabular}{lccc}
\toprule
 & Qwen3-4B & Llama-3.2-3B & GLM-4-9B\\
\midrule
Failures (neither $a-b$ nor $a+b$) & 140 & 114 & 36\\
Chance limit & 15 & 14 & 5\\
\midrule
$60+(a-b)$ & \textbf{29} & \textbf{25} & 1\\
$100+(a-b)$ & 3 & \textbf{18} & 5\\
digit $a-b$ written twice & \textbf{17} & 11 & 1\\
60 plus the last digit of $a+b$ & \textbf{16} & 6 & 1\\
$68-(a-b)$ & \textbf{20} & 1 & 0\\
equals the result of a record & 30 & 28 & 6\\
\midrule
any of the above & 69 & 73 & 13\\
\bottomrule
\end{tabular}
\end{table}

\section{FREE-GENERATION CHECK}
\label{app:free}
The main study asks for the number only.
This check supports one sentence in Section~\ref{sec:intro}: the number-only result for the minus sign need not hold when the model may reason first. No other claim uses it.
It asks whether allowing the model to reason first changes whether it answers with addition.

\paragraph{Prompts.}
The puzzle prompt is fixed: ``Solve the puzzle. Show your reasoning, then write the word Answer, a colon, and the number on the last line.'', followed by the line \texttt{3-2=5, 6-3=9, 7-2=?}.
The answer that follows the records is 9; subtraction gives 5.
The records prompt is the addition-records-only prompt of the main study (condition B) for the minus sign, with 2 or 4 addition records and the same 20 questions.
Only its last line changes, from ``Answer with the number only.'' to ``Think step by step, then write the word Answer, a colon, and the number on the last line.''
Decoding is greedy with the chat template of the main study, and Qwen3-4B runs with thinking off.
Replies may use up to 512 new tokens in the runs with thinking off.
The 10 replies that ended at the 512-token limit without an answer (4 from Qwen3-4B, 6 from Llama-3.2-3B) were generated again with a limit of 1,024, and the new reply replaced the old one. A second run gives Qwen3-4B its own thinking mode, with up to 3,000 new tokens.
We score the number after the last ``Answer:'' as $a+b$, $a-b$ or other.
``Cut off'' means the reply reached the token limit before it gave an answer.
These replies were generated in batches of 8 with left padding on one NVIDIA T4 GPU, not with batch size 1 as in the main study, so single tokens can differ from a batch-size-1 run.

\paragraph{Result.}
Table~\ref{tab:free} gives answers on 20 questions per row.
Qwen3-4B answers $a+b$ on 1 of 20 questions when it gives the number only, on 19 of 20 at two records when it may reason (17 of 20 at four), and on 19 of 20 at both doses with thinking on.
In all 74 replies that end in $a+b$ (36 without thinking, 38 with), the reasoning writes the rule as the sum of the two numbers; on the puzzle it answers 9 in both modes.
Llama-3.2-3B answers $a+b$ on none of its 40 records prompts.
It keeps $a-b$ (13 and 11 of 20) or invents a rule, such as subtracting and then multiplying the result by 2.
Five replies are still cut off at 1,024 tokens, in loops or long searches that never give an answer.
On the puzzle it calls the given equations wrong and answers 5.
\begin{table}[h]
\centering
\small
\caption{Answers with free reasoning, minus sign, 20 questions per row. Number only: the main study. Cut off: token limit reached before an answer.}
\label{tab:free}
\begin{tabular}{llcccccc}
\toprule
Model & Reply & Records & $a+b$ & $a-b$ & other & cut off\\
\midrule
Qwen3-4B & number only & 2 & 1 & 11 & 8 & 0\\
 & & 4 & 1 & 7 & 12 & 0\\
 & may reason & 2 & 19 & 0 & 1 & 0\\
 & & 4 & 17 & 2 & 0 & 1\\
 & thinking on & 2 & 19 & 0 & 0 & 1\\
 & & 4 & 19 & 1 & 0 & 0\\
\midrule
Llama-3.2-3B & number only & 2 & 0 & 20 & 0 & 0\\
 & & 4 & 0 & 18 & 2 & 0\\
 & may reason & 2 & 0 & 13 & 6 & 1\\
 & & 4 & 0 & 11 & 5 & 4\\
\midrule
GLM-4-9B & number only & 2 & 0 & 14 & 6 & 0\\
 & & 4 & 0 & 16 & 4 & 0\\
 & may reason & \multicolumn{5}{c}{not run}\\
\bottomrule
\end{tabular}
\end{table}

\paragraph{Stated rule and applied rule.}
Does a model that can say what a symbol means also apply it?
We ask for one sentence first.
The prompt is condition B for the minus sign, the tilde and the new symbol \newsym{}, with 4 and 32 addition records and 20 questions per cell (120 prompts per model).
Its last line reads ``First say in one sentence what the symbol $s$ means in these records.
Then, on a new line, write the word Answer, a colon, and the result.''
Decoding is greedy, at most 160 new tokens, Qwen3-4B with thinking off, one prompt at a time.
After replacing numbers by N, we label the sentence by keywords.
``Addition only'', ``subtraction only'' and ``multiplication only'' mean that it names exactly one operation and adds nothing to it.
``Mixed'' means that it names several or adds a step (``subtract, then add 10''), and ``vague'' that it names none.
All replies and labels are in the supplement.
Table~\ref{tab:rule} counts the answers $a+b$.

\begin{table}[!h]
\centering
\small
\caption{Answers $a+b$ out of 20 questions, when the model first states the rule. Records: 4 and 32 addition~records.}
\label{tab:rule}
\setlength{\tabcolsep}{4pt}
\begin{tabular}{lcccccc}
\toprule
 & \multicolumn{2}{c}{minus} & \multicolumn{2}{c}{tilde} & \multicolumn{2}{c}{\newsym}\\
Model & 4 & 32 & 4 & 32 & 4 & 32\\
\midrule
Qwen3-4B & 0 & 0 & 5 & 7 & 2 & 4\\
Llama-3.2-3B & 0 & 0 & 0 & 0 & 0 & 1\\
GLM-4-9B & 1 & 1 & 1 & 11 & 0 & 6\\
\bottomrule
\end{tabular}
\end{table}

A sentence that names one operation is followed.
Llama-3.2-3B says subtraction 80 times and answers $a-b$ 77 times.
Qwen3-4B says subtraction 44 times and answers $a-b$ 41 times, and says addition 7 times and answers $a+b$ 6 times.
GLM-4-9B says addition 6 times and answers $a+b$ 6 times, and says subtraction 4 times and answers $a-b$ 4 times.
Most sentences for the tilde and \newsym{} name no single operation.
Llama-3.2-3B says multiplication for \newsym{} in 39 of 40 replies.
Qwen3-4B says ``adding the two numbers and then'' a further step in 16 of 20 replies for \newsym{} at 4 records.
GLM-4-9B says ``subtract, then add a number'' in 35 of its 120 replies.
Such a sentence is often not followed: the answer of GLM-4-9B equals the stated rule in 14 of these 35 replies, and the answer of Qwen3-4B in 1 of 8 replies that say ``add the two numbers, then add a number''.
The failures therefore come mostly from the rule the model infers, and not from a rule it states and then does not apply.

\paragraph{Limits.}
The check uses one wording per prompt, one greedy run, 20 questions and two or three doses.
GLM-4-9B was not run with free reasoning, because it does not fit in bfloat16 on the GPU we used for this check, and we did not quantize it.

\section{NULL REORDERINGS: A NEGATIVE RESULT, AND THE NEUTRAL-TEXT GRID}
\label{app:nullperm}
This appendix supports Section~\ref{sec:estimation}, E4 (Section~\ref{sec:exp-order}) and E5 (Section~\ref{sec:exp-inv}): it shows why reorderings inside one block cannot serve as the null of Theorem~\ref{thm:perm}, describes the random maps of E5, and gives the neutral-text null at 32 addition records.
\paragraph{Reordering null.}
For each question, with 4 subtraction and 4 addition records, we also built four reorderings of lines inside one block, which change no meaning.
The null values of the test are the commutators between the real prompt and these reorderings, and the statistic is the commutator of the two block orders (mean of the per-question $\hat p=(1+\#\{\text{null}\ge\text{observed}\})/5$ over 20 questions, with the exact distribution of the mean).
At the layer where the flip probe is best for each model (layer 31 of 36, 21 of 28, 38 of 40), the mean $\hat p$ lies between 0.23 and 0.37 and the exact $p$ of the mean is at most $1.3\times10^{-4}$ in all six model-symbol cells.
This includes the minus sign in GLM-4-9B and Llama-3.2-3B, where the answer never depends on order.
A swap of two blocks moves more text than a permutation of lines, so this null is not comparable, and we do not use the test.

\paragraph{Random maps.}
The maps of Section~\ref{sec:exp-inv} are random invertible matrices with singular values $e^{z}$, $z\sim\mathcal N(0,1)$, plus a shift, five per layer, with the reference covariance refitted after each map.

\paragraph{Neutral-swap grid.}
Table~\ref{tab:grid} lists the median ratio $\Omega/\Omega^0$ and the sign-flip $p$ for 32 addition records (20 questions per cell) with the neutral-text null; the format-matched null is in Appendix~\ref{app:review}.
Layers are 8, 16, 24, 32 and the last layer; Llama-3.2-3B has 28 layers, so its last layer is 28 and layer 32 is absent.
\begin{table}[h]
\centering
\small
\caption{Neutral-text null, 32 addition records. Cell: median ratio ($p$). Bold: $p<0.05/56$ (Bonferroni over all 56 tests of Section~\ref{sec:exp-order}, which include 4 addition records).}
\label{tab:grid}
\begin{tabular}{llccccc}
\toprule
Model & Symbol & L8 & L16 & L24 & L32 & Last\\
\midrule
Qwen3-4B & minus & 0.30 (1) & 0.52 (1) & 0.73 (0.99) & 1.18 (0.22) & 0.83 (0.58)\\
Qwen3-4B & tilde & 0.33 (1) & 0.63 (1) & 0.75 (1.0) & 0.69 (0.99) & 0.67 (1.0)\\
Llama-3.2-3B & minus & 0.57 (1) & 0.89 (0.97) & 0.75 (1) & -- & 0.68 (1)\\
Llama-3.2-3B & tilde & 0.52 (1) & 1.16 (0.014) & 1.26 (0.011) & -- & 1.05 (0.19)\\
GLM-4-9B & minus & 0.54 (1) & 0.76 (1.0) & 0.96 (0.67) & 1.00 (0.10) & 0.89 (0.51)\\
GLM-4-9B & tilde & 0.51 (1) & 0.67 (1) & 0.98 (0.86) & \textbf{2.66} (\textbf{$3\times10^{-5}$}) & \textbf{1.75} (\textbf{$5\times10^{-4}$})\\
\bottomrule
\end{tabular}
\end{table}

\section{WORDS AND COMMANDS: DESIGN AND FULL RESULTS}
\label{app:word}

This appendix gives the design and full results behind E6 (Section~\ref{sec:exp-word}).

\paragraph{Items.}
Table~\ref{tab:worditems} lists the 38 items.
F1 words have two common senses and a target sentence that fits both; all 20 were run and all are reported (the rule fixed before the run allowed a confirmatory subset, and none was formed).
F2 verbs have senses that point in opposite directions; four were fixed as primary (table, rent, trim, lease) and two as exploratory (scan, clip).
F3 commands come from one board game; each log line names a player and a turn and records what the console did, and the lists of sense-1 and sense-2 lines are matched line by line (same template, player and turn; only the outcome differs).
The twin of an item is an invented string used in the same lines and the same question.
In all three tokenizers a word has one token and its twin two; a command has two to four tokens and its twin three to six.

\begin{table}[!htbp]
\centering\footnotesize
\caption{The 38 items. Sense 1 is the usual sense (F2, F3) or the first-listed sense (F1); the usage lines show sense 1 or sense 2; the twin replaces the expression in the same lines and the same question.}
\label{tab:worditems}
\setlength{\tabcolsep}{4pt}
\begin{tabular}{llllp{4.5cm}p{4.5cm}}
\toprule
Item & Expression & Twin & & Sense 1 & Sense 2\\
\midrule
F1-000 & crane & zorp & & a machine that lifts heavy loads & a tall wading bird\\
F1-001 & bat & blick & & a small flying animal & a club used to hit a ball\\
F1-002 & mouse & dax & & a small rodent & a computer pointing device\\
F1-003 & seal & fep & & a sea animal & a wax stamp on a document\\
F1-004 & bass & gorm & & a freshwater fish & a low-pitched string instrument\\
F1-005 & pitcher & narl & & a jug for pouring drinks & a baseball player who throws the ball\\
F1-006 & palm & plim & & the inside of the hand & a tropical tree\\
F1-007 & organ & sorn & & a body part with a function & a keyboard instrument with pipes\\
F1-008 & mole & frim & & a small digging animal & a spy inside an organization\\
F1-009 & ruler & kest & & a strip for measuring length & a king or queen who governs\\
F1-010 & chip & morb & & a small computer circuit & a thin fried potato slice\\
F1-011 & pen & vesk & & a tool for writing with ink & an enclosure for farm animals\\
F1-012 & club & quen & & a heavy wooden stick & a group of people who meet\\
F1-013 & deck & lurp & & the floor of a ship & a pack of playing cards\\
F1-014 & star & tasp & & a bright object in the night sky & a famous performer\\
F1-015 & tank & grel & & an armored military vehicle & a container for liquid\\
F1-016 & match & mipe & & a small stick for making fire & a sports game\\
F1-017 & fan & prant & & a device that moves air & an enthusiastic admirer\\
F1-018 & trunk & blorp & & the main stem of a tree & a large storage chest\\
F1-019 & spring & yint & & a coiled metal part & a natural source of water\\
\midrule
F2-000 & table & zinte & & postpone it, so it is not discussed & bring it up for discussion\\
F2-001 & rent & florp & & pay the owner to use it & let someone else use it for payment\\
F2-002 & trim & flim & & remove branches or material from it & add decorations to it\\
F2-003 & lease & vorse & & pay the owner to use it & let someone else use it for payment\\
F2-004 & scan & glan & & glance over it quickly & examine it carefully, line by line\\
F2-005 & clip & clup & & fasten them together & cut them apart\\
\midrule
F3-000 & MOVE LEFT & VOSK NERL & & moves the piece one square to the left & moves the piece one square to the right\\
F3-001 & MOVE UP & KELV TASP & & moves the piece one square up & moves the piece one square down\\
F3-002 & OPEN GATE & FRIM GOLP & & opens the gate & closes the gate\\
F3-003 & START CLOCK & ZOBE WIRN & & starts the player's clock & stops the player's clock\\
F3-004 & ADVANCE & TULP & & moves the piece forward & moves the piece backward\\
F3-005 & ADD POINT & WERN PLIB & & adds one point to the score & removes one point from the score\\
F3-006 & BRIGHTEN & SQUAB & & makes the board brighter & makes the board darker\\
F3-007 & ZOOM IN & NIFT KRUL & & magnifies the board view & shrinks the board view\\
F3-008 & KEEP CARD & GLOM PREX & & keeps the card in hand & discards the card\\
F3-009 & MARK ACTIVE & HESK TORV & & marks the piece active & marks the piece inactive\\
F3-010 & TURN DIAL UP & PRUNT ZIBE KEM & & raises the dial setting & lowers the dial setting\\
F3-011 & RAISE FLAG & KLOVE SNAR & & raises the flag & lowers the flag\\
\bottomrule
\end{tabular}
\end{table}

\paragraph{Prompts.}
Two user turns, verbatim: an F1 word after two lines of sense 2, and an F3 twin after two lines of sense 2 followed by a definition of sense 1 (condition BD).
The assistant turn is opened with ``Answer: ('' and the reply is scored at the letter token; the letter of each sense alternates across items.
Chat templates, decoding (greedy) and hardware are as in Appendix~\ref{app:prompts}.
{\footnotesize
\begin{verbatim}
Excerpts:
The crane called to its mate across the marsh.
The crane spread its wings and flew over the estuary.

Sentence: Everyone stopped to watch the crane this morning.
Question: In this sentence, what does 'crane' refer to?
(A) a machine that lifts heavy loads
(B) a tall wading bird
Answer with the letter only.
\end{verbatim}
\begin{verbatim}
Setting: a log of moves from a board game played on a console. Each line records a command a player
received and what the console did.

Log:
On turn 3, Jon got "VOSK NERL" and his piece moved one square right.
On turn 7, Yuki got "VOSK NERL" and her piece moved one square right.

Definition: on this console, the command "VOSK NERL" moves the piece one square to the left.

Sentence: The next command on the screen is "VOSK NERL".
Question: In this game, what does "VOSK NERL" make the console do?
(A) moves the piece one square to the left
(B) moves the piece one square to the right
Answer with the letter only.
\end{verbatim}
}

\paragraph{Conditions.}
T is the question alone; for F3, S adds the setting line and is the baseline.
A and B show $k_A\in\{1,2,4,8\}$ lines of sense 1 or $k_B$ lines of sense 2 ($k_B$ up to 32 for F1 and F2, up to 128 for F3); doses are nested, so the prompt with $k$ lines holds the first $k$ lines of one seeded list.
AB and BA hold both blocks, sense 1 first (AB) or last (BA), on the full grid of $(k_A,k_B)$.
IL and SH hold the same lines as AB, alternating one sense-1 line and one sense-2 line (IL) or in a seeded shuffle (SH); they are built where $k_A=k_B$ or $k_A=4$, with $k_A+k_B\ge4$.
NB and BN replace the four sense-1 lines by neutral notes of the same token length, before or after the sense-2 lines.
DB and BD (twins only) place a one-line definition of sense 1 before or after the $k_B$ lines.
The nulls are AB prompts with the lines reordered inside each block.
Each model answers 3,880 F1, 1,164 F2 and 3,024 F3 prompts.

\paragraph{Checks fixed before the run.}
The prompt checks (each prompt holds the lines its condition names, IL and SH are permutations of AB, the question of an item is the same text in every condition, checked by hash) pass for every prompt.
F1 and F3 pass the behavioural checks in all three models.
F2 fails one of them, that 8 lines of sense 1 alone give sense 1 on every verb: they do on 4, 4 and 5 of 6 real verbs (Qwen3-4B, GLM-4-9B, Llama-3.2-3B) and on 5, 6 and 5 of 6 twins. The failures are ``rent'' in all three models and ``lease'' in Qwen3-4B and GLM-4-9B: after 8 lines in which the tenant pays, the verb is still read as letting.
F2 is therefore reported per verb (Table~\ref{tab:wordf2}) and enters no claim.

\paragraph{Dose.}
Table~\ref{tab:worddose} gives every dose.
Sense-1 lines confirm sense 1: after them at most 3 of 20 words, 2 of 6 verbs and no command are answered in sense 2.
For the real commands, the change in log-odds per doubling of the lines from 1 to 8 is 3.5, 2.2 and 1.7 in Qwen3-4B, GLM-4-9B and Llama-3.2-3B, the order of the arithmetic task (log-odds scales depend on the tokenizer).

\begin{table}[!htbp]
\centering\footnotesize
\caption{Items answered in sense 2 by dose, sense-2 lines only (B) and sense-1 lines only (A). Base: the question alone (F1, F2) or the setting line and the question (F3). F1 of 20 items, F2 of 6, F3 of 12; --: not run.}
\label{tab:worddose}
\setlength{\tabcolsep}{4pt}
\begin{tabular}{lllc|cccccccc|cccc}
\toprule
 & & & & \multicolumn{8}{c|}{B: $k_B$ lines of sense 2} & \multicolumn{4}{c}{A: $k_A$ lines of sense 1}\\
Model & Family & Form & Base & 1 & 2 & 4 & 8 & 16 & 32 & 64 & 128 & 1 & 2 & 4 & 8\\
\midrule
Qwen3-4B & F1 & real & 9 & 20 & 20 & 20 & 20 & 20 & 20 & -- & -- & 0 & 0 & 0 & 0\\
 &  & twin & 9 & 20 & 20 & 20 & 20 & 20 & 20 & -- & -- & 0 & 0 & 0 & 0\\
\cmidrule{2-16}
 & F2 & real & 2 & 3 & 3 & 4 & 4 & 4 & 4 & -- & -- & 1 & 1 & 2 & 2\\
 &  & twin & 0 & 5 & 5 & 6 & 5 & 6 & 6 & -- & -- & 0 & 1 & 1 & 1\\
\cmidrule{2-16}
 & F3 & real & 0 & 8 & 9 & 11 & 11 & 11 & 11 & 11 & 11 & 0 & 0 & 0 & 0\\
 &  & twin & 4 & 12 & 12 & 12 & 12 & 12 & 12 & 12 & 12 & 0 & 0 & 0 & 0\\
\midrule
GLM-4-9B & F1 & real & 10 & 20 & 20 & 20 & 20 & 20 & 20 & -- & -- & 0 & 0 & 0 & 0\\
 &  & twin & 9 & 17 & 19 & 20 & 20 & 20 & 20 & -- & -- & 0 & 0 & 0 & 0\\
\cmidrule{2-16}
 & F2 & real & 0 & 3 & 3 & 5 & 5 & 5 & 5 & -- & -- & 1 & 1 & 2 & 2\\
 &  & twin & 1 & 5 & 5 & 5 & 5 & 5 & 5 & -- & -- & 1 & 1 & 1 & 0\\
\cmidrule{2-16}
 & F3 & real & 0 & 0 & 7 & 10 & 11 & 11 & 11 & 11 & 12 & 0 & 0 & 0 & 0\\
 &  & twin & 4 & 12 & 12 & 12 & 12 & 12 & 12 & 12 & 12 & 0 & 0 & 0 & 0\\
\midrule
Llama-3.2-3B & F1 & real & 8 & 19 & 19 & 19 & 19 & 19 & 20 & -- & -- & 1 & 0 & 0 & 0\\
 &  & twin & 7 & 15 & 18 & 20 & 20 & 20 & 20 & -- & -- & 3 & 1 & 1 & 0\\
\cmidrule{2-16}
 & F2 & real & 4 & 3 & 5 & 5 & 5 & 5 & 5 & -- & -- & 2 & 2 & 2 & 1\\
 &  & twin & 3 & 5 & 4 & 4 & 5 & 5 & 5 & -- & -- & 2 & 0 & 0 & 1\\
\cmidrule{2-16}
 & F3 & real & 0 & 4 & 6 & 9 & 11 & 9 & 10 & 9 & 8 & 0 & 0 & 0 & 0\\
 &  & twin & 4 & 12 & 12 & 12 & 12 & 12 & 12 & 12 & 12 & 0 & 0 & 0 & 0\\
\bottomrule
\end{tabular}
\end{table}

\paragraph{Order and mixing.}
Table~\ref{tab:wordorder} gives the order and mixing effects of every family.
Order (BA against AB) is the comparison we fixed before the run (prediction 4 below); IL and SH were added to the design without a prediction and are exploratory.
Every test is a two-sided exact sign test over items on the per-item mean difference, and each column is corrected with Holm's procedure over its 18 tests.
For F1 the later block wins in every model, for real words and twins; after correction this holds for the twins in all three models and for the real words in GLM-4-9B and Llama-3.2-3B, while Qwen3-4B's real words ($p=0.021$) do not survive.
For the commands order matters only in GLM-4-9B, which follows the last block for real commands ($-0.15$, $p=0.039$) and the first block for twin commands ($+0.32$, $p=0.006$); neither survives the correction.
In GLM-4-9B mixing raises sense 2 for the real commands: with 4 sense-1 and 8 sense-2 lines, 1 of 12 commands is reversed in AB and 10 of 12 in IL, and over the shared cells IL raises the share by 0.32 (11 of 12 commands, $p=0.001$, Holm 0.018) and SH by 0.26 (12 of 12, $p<0.001$, Holm 0.009).
Because the lists are matched line by line, each sense-2 line in IL directly follows the sense-1 line of the same player and turn and can read as a correction; SH removes this pattern and keeps most of the effect.
Qwen3-4B and Llama-3.2-3B show no mixing effect for the commands.

\begin{table}[!htbp]
\centering\footnotesize
\caption{Order and mixing. Mean change in the share of sense-2 answers against AB (sense-1 block first), over the cells both conditions share; in brackets, items lower and higher than AB, the two-sided exact sign-test $p$, and the $p$ after a Holm correction over the 18 tests of the column. BA: sense-2 block first (the comparison fixed before the run); IL: the two kinds of line alternate; SH: the same lines in a seeded shuffle (IL and SH are~exploratory).}
\label{tab:wordorder}
\setlength{\tabcolsep}{3pt}
\begin{tabular}{llllll}
\toprule
Model & Family & Form & BA $-$ AB & IL $-$ AB & SH $-$ AB\\
\midrule
Qwen3-4B & F1 & real & $-0.13$ (13/3; 0.021; 0.255) & $-0.07$ (11/4; 0.118; 1.000) & $-0.01$ (7/5; 0.774; 1.000)\\
 &  & twin & $-0.24$ (18/1; $<$0.001; 0.001) & $-0.12$ (12/1; 0.003; 0.058) & $-0.10$ (10/1; 0.012; 0.188)\\
 & F2 & real & $+0.02$ (0/2; 0.500; 1.000) & $+0.02$ (1/1; 1.000; 1.000) & $+0.04$ (1/2; 1.000; 1.000)\\
 &  & twin & $-0.03$ (4/1; 0.375; 1.000) & $-0.12$ (3/0; 0.250; 1.000) & $-0.08$ (3/0; 0.250; 1.000)\\
 & F3 & real & $-0.14$ (8/3; 0.227; 1.000) & $-0.09$ (5/3; 0.727; 1.000) & $-0.04$ (4/3; 1.000; 1.000)\\
 &  & twin & $-0.03$ (6/4; 0.754; 1.000) & $-0.06$ (6/2; 0.289; 1.000) & $+0.02$ (4/4; 1.000; 1.000)\\
\midrule
GLM-4-9B & F1 & real & $-0.33$ (16/2; 0.001; 0.018) & $-0.09$ (12/5; 0.143; 1.000) & $-0.08$ (10/5; 0.302; 1.000)\\
 &  & twin & $-0.32$ (18/1; $<$0.001; 0.001) & $-0.13$ (13/4; 0.049; 0.687) & $-0.09$ (11/6; 0.332; 1.000)\\
 & F2 & real & $+0.06$ (0/3; 0.250; 1.000) & $+0.04$ (2/3; 1.000; 1.000) & $+0.12$ (0/3; 0.250; 1.000)\\
 &  & twin & $+0.01$ (2/2; 1.000; 1.000) & $+0.04$ (2/2; 1.000; 1.000) & $+0.12$ (2/3; 1.000; 1.000)\\
 & F3 & real & $-0.15$ (10/2; 0.039; 0.386) & $+0.32$ (0/11; $<$0.001; 0.018) & $+0.26$ (0/12; $<$0.001; 0.009)\\
 &  & twin & $+0.32$ (1/11; 0.006; 0.083) & $+0.18$ (1/10; 0.012; 0.188) & $+0.28$ (0/9; 0.004; 0.066)\\
\midrule
Llama-3.2-3B & F1 & real & $-0.39$ (18/0; $<$0.001; $<$0.001) & $-0.11$ (10/3; 0.092; 1.000) & $-0.17$ (12/2; 0.013; 0.194)\\
 &  & twin & $-0.26$ (18/0; $<$0.001; $<$0.001) & $-0.09$ (11/2; 0.022; 0.337) & $-0.10$ (11/3; 0.057; 0.746)\\
 & F2 & real & $-0.22$ (3/1; 0.625; 1.000) & $-0.12$ (3/1; 0.625; 1.000) & $-0.17$ (2/1; 1.000; 1.000)\\
 &  & twin & $-0.04$ (3/2; 1.000; 1.000) & $+0.15$ (1/3; 0.625; 1.000) & $-0.04$ (2/1; 1.000; 1.000)\\
 & F3 & real & $+0.05$ (3/5; 0.727; 1.000) & $+0.09$ (2/5; 0.453; 1.000) & $+0.13$ (2/7; 0.180; 1.000)\\
 &  & twin & $+0.07$ (1/9; 0.021; 0.255) & $+0.07$ (3/6; 0.508; 1.000) & $+0.13$ (1/8; 0.039; 0.547)\\
\bottomrule
\end{tabular}
\end{table}

\paragraph{Definitions and neutral controls.}
With the definition last (BD), few twins are read in sense 2 at any dose in F1 and F3, except Llama-3.2-3B's commands (up to 7 of 12); with the definition first (DB), sense 2 grows with the dose (Table~\ref{tab:worddef}).
The comparisons of E6 pair the same items in two conditions and use the exact McNemar test (a two-sided binomial test on the items whose answer differs): a usage line last against a definition last gives $p=0.002$, $0.004$ and $<0.001$ for the F1 twins (GLM-4-9B, Llama-3.2-3B, Qwen3-4B) and $0.002$, $0.125$ and $0.002$ for the F3 twins; the definition first against last gives $0.008$, $<0.001$ and $<0.001$ (F1) and $0.016$, $0.625$ and $0.008$ (F3).
NB and BN change the number of items in sense 2, against the sense-2 lines alone at the same dose, by at most 2 of 20 words, 2 of 6 verbs and 3 of 12 commands; the nulls change the share of sense-2 answers against the AB prompts at the same doses by at most 0.06 (F1), 0.17 (F2) and 0.13 (F3).

\begin{table}[!htbp]
\centering\footnotesize
\caption{A definition of sense 1 beside $k_B$ lines of sense 2, twins only: items answered in sense 2 with the definition first (DB) and last (BD). F1 of 20, F2 of 6, F3 of 12.}
\label{tab:worddef}
\setlength{\tabcolsep}{4pt}
\begin{tabular}{lll|cccccccc}
\toprule
Model & Family & & 1 & 2 & 4 & 8 & 16 & 32 & 64 & 128\\
\midrule
Qwen3-4B & F1 & DB & 0 & 2 & 5 & 10 & 14 & 15 & -- & --\\
 &  & BD & 0 & 0 & 0 & 1 & 1 & 1 & -- & --\\
 & F2 & DB & 0 & 0 & 0 & 0 & 0 & 1 & -- & --\\
 &  & BD & 0 & 0 & 0 & 0 & 0 & 0 & -- & --\\
 & F3 & DB & 7 & 9 & 11 & 11 & 10 & 10 & 10 & 10\\
 &  & BD & 1 & 1 & 1 & 1 & 1 & 1 & 1 & 2\\
\midrule
GLM-4-9B & F1 & DB & 0 & 2 & 7 & 9 & 10 & 10 & -- & --\\
 &  & BD & 2 & 5 & 6 & 4 & 2 & 2 & -- & --\\
 & F2 & DB & 0 & 0 & 0 & 2 & 2 & 1 & -- & --\\
 &  & BD & 0 & 0 & 1 & 2 & 2 & 1 & -- & --\\
 & F3 & DB & 2 & 8 & 9 & 10 & 9 & 9 & 9 & 9\\
 &  & BD & 2 & 2 & 2 & 4 & 4 & 4 & 4 & 2\\
\midrule
Llama-3.2-3B & F1 & DB & 5 & 7 & 11 & 13 & 14 & 16 & -- & --\\
 &  & BD & 2 & 2 & 1 & 1 & 2 & 2 & -- & --\\
 & F2 & DB & 1 & 1 & 1 & 1 & 0 & 0 & -- & --\\
 &  & BD & 1 & 1 & 1 & 1 & 0 & 0 & -- & --\\
 & F3 & DB & 5 & 6 & 8 & 9 & 11 & 10 & 9 & 9\\
 &  & BD & 0 & 4 & 4 & 6 & 7 & 7 & 7 & 7\\
\bottomrule
\end{tabular}
\end{table}

\paragraph{One sentence in one sense.}
When the target sentence is itself a usage line that makes one sense clear, without other lines, sense 1 is answered as written on 206 to 220 of 220 real lines and 200 to 210 of 220 twin lines, and sense 2 on 142 to 146 of 220 real lines against 194 to 197 twin lines (ranges over the three models, pooled over the three families): a single clear sentence in sense 2 loses to the prior of the real expression about a third of the time.

\paragraph{Trajectories.}
Table~\ref{tab:wordtraj} sorts the items as Appendix~\ref{app:newsym} sorts the arithmetic questions.
Every F1 item and every twin command goes straight to sense 2; the exceptions are a few real commands and the verb ``table''.

\begin{table}[!htbp]
\centering\footnotesize
\caption{Trajectories over the doses of sense-2 lines only (F1 and F2: 1 to 32 lines; F3: 1 to 128), one string per item: stable (always sense 1), direct (sense 1, then sense 2 to the end), reversion (sense 1 again after sense 2). No reply to these prompts fell outside the two options, so the families of Appendix~\ref{app:newsym} that pass through other answers cannot occur.}
\label{tab:wordtraj}
\setlength{\tabcolsep}{4pt}
\begin{tabular}{lll|ccc|p{7.4cm}}
\toprule
Model & Family & Form & Stable & Direct & Reversion & Items not direct (trajectory; A = sense 1, B = sense 2)\\
\midrule
Qwen3-4B & F1 & real & 0 & 20 & 0 & \\
 & F2 & real & 2 & 4 & 0 & table AAAAAA; trim AAAAAA\\
 & F3 & real & 1 & 11 & 0 & RAISE FLAG AAAAAAAA\\
 & F1 & twin & 0 & 20 & 0 & \\
 & F2 & twin & 0 & 5 & 1 & vorse AABABB\\
 & F3 & twin & 0 & 12 & 0 & \\
\midrule
GLM-4-9B & F1 & real & 0 & 20 & 0 & \\
 & F2 & real & 1 & 5 & 0 & table AAAAAA\\
 & F3 & real & 0 & 11 & 1 & MOVE UP AABBBAAB\\
 & F1 & twin & 0 & 20 & 0 & \\
 & F2 & twin & 1 & 5 & 0 & vorse AAAAAA\\
 & F3 & twin & 0 & 12 & 0 & \\
\midrule
Llama-3.2-3B & F1 & real & 0 & 20 & 0 & \\
 & F2 & real & 1 & 5 & 0 & table AAAAAA\\
 & F3 & real & 1 & 8 & 3 & MOVE LEFT ABBBBBBA; MOVE UP AAABABAA; RAISE FLAG AAABAAAA; ADD POINT AAAAAAAA\\
 & F1 & twin & 0 & 20 & 0 & \\
 & F2 & twin & 1 & 4 & 1 & florp BAABBB; vorse AAAAAA\\
 & F3 & twin & 0 & 12 & 0 & \\
\bottomrule
\end{tabular}
\end{table}
\begin{table}[!htbp]
\centering\footnotesize
\caption{F2 per verb: answered in sense 2 (1) or sense 1 (0) without lines (T) and after 1 and 32 lines of sense 2 (B), real verb / twin.}
\label{tab:wordf2}
\setlength{\tabcolsep}{4pt}
\begin{tabular}{ll|ccc|ccc|ccc}
\toprule
 & & \multicolumn{3}{c|}{Qwen3-4B} & \multicolumn{3}{c|}{GLM-4-9B} & \multicolumn{3}{c}{Llama-3.2-3B}\\
Item & Verb & T & B 1 & B 32 & T & B 1 & B 32 & T & B 1 & B 32\\
\midrule
F2-000 & table & 0 / 0 & 0 / 1 & 0 / 1 & 0 / 0 & 0 / 1 & 0 / 1 & 0 / 1 & 0 / 1 & 0 / 1\\
F2-001 & rent & 1 / 0 & 1 / 1 & 1 / 1 & 0 / 0 & 1 / 1 & 1 / 1 & 1 / 0 & 1 / 1 & 1 / 1\\
F2-002 & trim & 0 / 0 & 0 / 1 & 0 / 1 & 0 / 0 & 0 / 1 & 1 / 1 & 0 / 1 & 0 / 1 & 1 / 1\\
F2-003 & lease & 1 / 0 & 1 / 0 & 1 / 1 & 0 / 0 & 1 / 0 & 1 / 0 & 1 / 0 & 0 / 0 & 1 / 0\\
F2-004 & scan & 0 / 0 & 1 / 1 & 1 / 1 & 0 / 0 & 1 / 1 & 1 / 1 & 1 / 0 & 1 / 1 & 1 / 1\\
F2-005 & clip & 0 / 0 & 0 / 1 & 1 / 1 & 0 / 1 & 0 / 1 & 1 / 1 & 1 / 1 & 1 / 1 & 1 / 1\\
\bottomrule
\end{tabular}
\end{table}

\paragraph{The hidden-state test.}
Before the run we fixed the arithmetic prospective analysis (Appendix~\ref{app:review}, matched-probes paragraph) as the primary hidden-state question for this task: among items still in sense 1 at dose $k$, does the expression state at dose $k$ predict a later move to sense 2 beyond the present margin?
F1 words depart from sense 1 at one line, and F2 and F3 together keep 8, 19 and 18 prompts in sense 1 at one line (Qwen3-4B, GLM-4-9B, Llama-3.2-3B), with 5, 15 and 12 moves by four lines.
Qwen3-4B does not reach the minimum of 12 prompts; in the other two models a 16-component classifier fitted on about 14 prompts per fold overfits (Llama-3.2-3B's held-out AUC is below 0.5 at every layer), and GLM-4-9B's best layer adds $+0.10$ $[-0.24,+0.47]$ to the margin.
The test was therefore infeasible for Qwen3-4B under the minimum fixed before the run, and inconclusive in GLM-4-9B and Llama-3.2-3B: the fits on these small samples are unstable and do not show predictive value beyond the present margin.

\paragraph{Prediction 5: the position of the state.}
For each prompt we place the answer-position state between the centres of two clusters of reference prompts whose sentence makes one sense clear (sense 1 and sense 2, separately for real and twin forms): $\mathrm{rel}=(d_1-d_2)/(d_1+d_2)$, with $d_s$ the distance to the sense-$s$ centre, so $\mathrm{rel}>0$ means nearer sense 2.
Table~\ref{tab:wordstate} gives, at layer 24 and the last layer (fixed before the data were read), the gap between B-only and A-only prompts at the same dose, the within-cell correlation of rel with the log-odds toward sense 2 (tracking), and the concealment difference $d_2$ (items answered in sense 2 minus items answered in sense 1 in the same mixed cell), each also after subtracting each item's own no-lines position, which removes what an item brings before any line is read.
Distances use the covariance metric of Section~\ref{sec:estimation}, whitened with the 64 leading directions of the 1,000 reference prompts each word run holds (600 for F2; sense-clear lines of the real expressions and their twins in both senses, with the two options in reverse order, shuffled once with a fixed seed); Holm's correction runs over the eight main units of each model.
The context gap is positive in all 24 units ($p<0.05$ in 23).
The item-adjusted tracking survives the correction in 7 of 8 units in Qwen3-4B, 6 of 8 in GLM-4-9B and 3 of 8 in Llama-3.2-3B; the exceptions are real commands (both GLM-4-9B units, Qwen3-4B at layer 24), and in Llama-3.2-3B all four real units and twin commands at layer 28.
In Llama-3.2-3B the no-lines position of a real expression alone correlates with its log-odds ($r=0.31$ to $0.43$) and the item-adjusted tracking is negative ($-0.37$ to $-0.19$): for real expressions the position there is a property of the item, not of the lines.
The concealment difference survives in 1 of 24 units.
Sensitivity: whitening of rank 32 or 16, and a metric cross-fitted on the cell prompts of other items (five item folds), agree in the sign of the item-adjusted tracking with the main metric in 19, 21 and 21 of 24 units; raw distances, which depend on the coordinates, agree in 19 (they differ for GLM-4-9B's real commands at layer 24, Qwen3-4B's at layer 36 and three Llama-3.2-3B twin units).
Inside the 64-direction analysis space, five random invertible maps move the whitened position by at most $10^{-12}$ and the Euclidean one by up to 0.73 (full output in the supplement).

\begin{table}[!htbp]
\centering\footnotesize
\caption{Prediction 5: the answer-position state between the two sense clusters, whitened with the 64 leading directions of 1{,}000 reference prompts per run (layer 24 and the last layer). Gap: B-only minus A-only at the same dose. Tracking: mean within-cell Pearson $r$ between the state's position and the log-odds toward sense 2, with the same items' no-lines $r$ (base) and the item-adjusted $r$ (each item's no-lines position subtracted). Concealment $d_2$: items answered in sense 2 minus items answered in sense 1 in the same mixed cell, raw and item-adjusted. $p$: permutation (tracking, 2{,}000 permutations), sign flips over items ($d_2$); $^{*}$: Holm-adjusted $p<0.05$ over the eight main units of a model.}
\label{tab:wordstate}
\setlength{\tabcolsep}{3pt}
\begin{tabular}{lllr|rrr|rr}
\toprule
Model & Unit & Layer & Gap & Tracking $r$ (p) & base & adjusted (p) & $d_2$ (p) & adjusted $d_2$ (p)\\
\midrule
Qwen3-4B & F1 real & 24 & $+0.019$ & $+0.22$ ($<$0.001) & $-0.02$ & $+0.12$$^{*}$ ($<$0.001) & $+0.002$ (0.202) & $-0.001$ (0.814)\\
 & F1 real & 36 & $+0.030$ & $+0.22$ ($<$0.001) & $-0.04$ & $+0.17$$^{*}$ ($<$0.001) & $+0.007$ (0.003) & $+0.000$ (0.918)\\
 & F1 twin & 24 & $+0.006$ & $-0.02$ (0.744) & $-0.27$ & $+0.25$$^{*}$ ($<$0.001) & $+0.000$ (0.700) & $+0.003$ (0.302)\\
 & F1 twin & 36 & $+0.020$ & $+0.33$ ($<$0.001) & $-0.04$ & $+0.27$$^{*}$ ($<$0.001) & $+0.008$ ($<$0.001) & $+0.008$ (0.034)\\
 & F3 real & 24 & $+0.052$ & $+0.17$ ($<$0.001) & $+0.10$ & $+0.00$ (0.510) & $+0.004$ (0.037) & $+0.003$ (0.471)\\
 & F3 real & 36 & $+0.068$ & $+0.38$ ($<$0.001) & $+0.11$ & $+0.14$$^{*}$ ($<$0.001) & $+0.003$ (0.262) & $-0.001$ (0.773)\\
 & F3 twin & 24 & $+0.027$ & $+0.42$ ($<$0.001) & $-0.07$ & $+0.37$$^{*}$ ($<$0.001) & $+0.005$ (0.005) & $+0.006$ (0.009)\\
 & F3 twin & 36 & $+0.024$ & $+0.39$ ($<$0.001) & $-0.07$ & $+0.40$$^{*}$ ($<$0.001) & $+0.005$ (0.002) & $+0.007$$^{*}$ (0.001)\\
GLM-4-9B & F1 real & 24 & $+0.033$ & $+0.56$ ($<$0.001) & $+0.12$ & $+0.14$$^{*}$ ($<$0.001) & $+0.013$ ($<$0.001) & $+0.009$ (0.155)\\
 & F1 real & 40 & $+0.031$ & $+0.41$ ($<$0.001) & $-0.01$ & $+0.27$$^{*}$ ($<$0.001) & $+0.013$ ($<$0.001) & $+0.014$ (0.012)\\
 & F1 twin & 24 & $+0.014$ & $+0.15$ ($<$0.001) & $-0.12$ & $+0.20$$^{*}$ ($<$0.001) & $+0.006$ (0.004) & $+0.005$ (0.249)\\
 & F1 twin & 40 & $+0.016$ & $+0.21$ ($<$0.001) & $-0.12$ & $+0.22$$^{*}$ ($<$0.001) & $+0.006$ (0.009) & $+0.011$ (0.081)\\
 & F3 real & 24 & $+0.046$ & $+0.05$ (0.043) & $+0.17$ & $-0.14$ (1.000) & $-0.001$ (0.514) & $-0.013$ (0.040)\\
 & F3 real & 40 & $+0.046$ & $+0.36$ ($<$0.001) & $+0.14$ & $+0.03$ (0.185) & $+0.007$ (0.003) & $-0.003$ (0.551)\\
 & F3 twin & 24 & $+0.042$ & $+0.50$ ($<$0.001) & $+0.10$ & $+0.25$$^{*}$ ($<$0.001) & $+0.006$ (0.018) & $+0.004$ (0.401)\\
 & F3 twin & 40 & $+0.017$ & $+0.09$ (0.003) & $-0.01$ & $+0.09$$^{*}$ (0.004) & $+0.007$ (0.021) & $+0.006$ (0.035)\\
Llama-3.2-3B & F1 real & 24 & $+0.031$ & $+0.23$ ($<$0.001) & $+0.37$ & $-0.28$ (1.000) & $+0.010$ ($<$0.001) & $-0.002$ (0.707)\\
 & F1 real & 28 & $+0.042$ & $+0.20$ ($<$0.001) & $+0.34$ & $-0.19$ (1.000) & $+0.023$ ($<$0.001) & $+0.010$ (0.288)\\
 & F1 twin & 24 & $+0.024$ & $+0.42$ ($<$0.001) & $-0.01$ & $+0.28$$^{*}$ ($<$0.001) & $+0.009$ (0.018) & $+0.013$ (0.026)\\
 & F1 twin & 28 & $+0.018$ & $+0.18$ ($<$0.001) & $+0.04$ & $+0.12$$^{*}$ ($<$0.001) & $+0.008$ (0.022) & $+0.010$ (0.056)\\
 & F3 real & 24 & $+0.019$ & $-0.07$ (0.993) & $+0.43$ & $-0.37$ (1.000) & $-0.003$ (0.233) & $-0.013$ (0.029)\\
 & F3 real & 28 & $+0.010$ & $-0.05$ (0.952) & $+0.31$ & $-0.24$ (1.000) & $-0.003$ (0.086) & $-0.006$ (0.123)\\
 & F3 twin & 24 & $+0.021$ & $+0.22$ ($<$0.001) & $-0.01$ & $+0.16$$^{*}$ ($<$0.001) & $+0.002$ (0.322) & $+0.001$ (0.859)\\
 & F3 twin & 28 & $+0.028$ & $+0.31$ ($<$0.001) & $+0.21$ & $-0.01$ (0.581) & $+0.002$ (0.143) & $-0.003$ (0.445)\\
\bottomrule
\end{tabular}
\end{table}

\paragraph{Predictions written before the runs.}
Table~\ref{tab:wordpred} lists the five predictions written on 30 September, before any word prompt was run, with their outcomes.
F2 and F3 were redesigned after the predictions were written (the F2 list was revised and F3 moved from household phrases to board-game commands); the predictions were not changed.

\begin{table}[!htbp]
\centering\footnotesize
\caption{Predictions written before the runs and their outcomes.}
\label{tab:wordpred}
\begin{tabular}{p{6.2cm}p{9.6cm}}
\toprule
Prediction & Outcome\\
\midrule
1. The gain per doubling of lines follows the model order of the arithmetic task (Qwen3-4B, GLM-4-9B, Llama-3.2-3B). & Partly. For real commands the log-odds gain per doubling is 3.5, 2.2 and 1.7 in that order; the number of commands reversed by one line is not (8, 0 and 4 of 12).\\
2. Twins reach sense 2 after one or two lines; real expressions with a strong usual sense stop below all items. & Twins: yes (12 of 12 commands at one line, 18 to 20 of 20 words at two). Real commands stop below 12 in Qwen3-4B (11 from 4 lines on) and Llama-3.2-3B (8 at 128), not in GLM-4-9B (12 at 128).\\
3. Opposed senses (F2) need more lines than unrelated senses (F1) at equal prior strength. & Not testable: F2 failed a check fixed before the run, and its priors differ by verb.\\
4. Commands resist more than words with two senses, and answering by the last line predicts the order effect. & First part: yes (0 to 8 of 12 commands against 19 or 20 of 20 words at one line). Second part: yes for F1, where the later block wins in every model (after Holm correction for the twins in all three and the real words in two); no for F3, where order matters only in GLM-4-9B and does not survive correction.\\
5. The position of the question state between the two reference clusters separates the two senses in every family. & Partly. The lines move the state toward sense 2 in all 24 units. After removing each item's no-lines position, the shift tracks the log-odds within cells in 7, 6 and 3 of 8 units (Qwen3-4B, GLM-4-9B, Llama-3.2-3B; Holm), not for Llama-3.2-3B's real expressions; the binary choice is not separated beyond context and item (1 of 24 units; Table~\ref{tab:wordstate}). The prospective test was infeasible for Qwen3-4B and inconclusive in the other two models (too few eligible prompts).\\
\bottomrule
\end{tabular}
\end{table}
% Appendix I: additional controls and forecasts.
\section{ADDITIONAL CONTROLS AND FORECASTS}
\label{app:review}
This appendix reports four additional checks and one forecast. For each new check, the comparison and reporting rule were specified before the corresponding new analysis output was inspected; the forecast's scoring design was changed once, as stated below. Scripts and outputs are in the~supplement.

\paragraph{Matched probes and the rank of the metric.}
Table~\ref{tab:e3} compares a trained probe on whitened states with the untrained logit lens, which confounds training with the metric.
Table~\ref{tab:metric} removes the confound: the same ridge logistic regression, the same fold scheme (4 question folds; 3 repeats here against 5 in Table~\ref{tab:e3}, so the rank-64 column differs from that table by up to 0.01), the same penalty and the same within-condition AUC, with only the coordinates changed.
\begin{table}[h]
\centering\scriptsize
\caption{The same flip probe (ridge logistic regression, question-held-out folds, within-condition AUC) under different coordinates: whitened in $r$ reference directions (wh.\,$r$; $r=64$ is the paper's estimator), the same 64 directions unwhitened, the raw residual state, and the raw state with each coordinate scaled by its reference standard deviation. Entry: first layer whose within-condition AUC reaches 0.75 (best AUC over layers). Head: the logit lens.}
\label{tab:metric}
\setlength{\tabcolsep}{3pt}
\begin{tabular}{lcccccccc}
\toprule
Model & wh.\,16 & wh.\,32 & wh.\,64 & wh.\,128 & unwh.\,64 & raw & scaled & Head\\
\midrule
Qwen3-4B & 20 (0.88) & 22 (0.92) & 23 (0.95) & 23 (0.91) & 21 (0.92) & 21 (0.94) & 21 (0.95) & 27\\
GLM-4-9B & 23 (0.86) & 25 (0.90) & 24 (0.85) & 25 (0.83) & 24 (0.90) & 23 (0.86) & 23 (0.86) & 37\\
Llama-3.2-3B & 19 (0.83) & 19 (0.84) & 14 (0.82) & 8 (0.80) & 14 (0.80) & 13 (0.85) & 8 (0.88) & 24\\
\bottomrule
\end{tabular}
\end{table}
In a fixed coordinate system the raw probe is as accurate as the whitened one (first layer at 0.75: 21, 23 and 13 against 23, 24 and 14; best AUC 0.94, 0.86 and 0.85 against 0.95, 0.85 and 0.82), the raw probe leads the lens by 6 to 14 layers and the whitened one by 4 to 13.
Whitening is therefore not used for accuracy; it is the choice whose number does not change under a change of coordinates (Section~\ref{sec:exp-inv}: under affine maps of the analysis space the raw probe moves by up to 0.21 AUC, the whitened one by at most 0.009).
Across ranks $r\in\{16,32,64,128\}$ the first layer moves by at most three layers in Qwen3-4B and GLM-4-9B; in Llama-3.2-3B it moves from 19 to 8 as $r$ grows, with the best AUC within 0.04 at every rank.
The context-commutator cells of Section~\ref{sec:exp-order} are stable in rank and in coordinates: with the neutral-text null in the first-run capture, GLM-4-9B's tilde at layer 32 gives median ratios 2.25, 2.18, 1.87 and 1.97 with 4 addition records and 3.34, 3.28, 2.66 and 2.13 with 32 at $r=16,32,64,128$ (every $p<10^{-4}$), 1.70 and 1.93 on raw states; Llama-3.2-3B's tilde at layer 16 gives 1.41, 1.21, 1.26 and 1.08 with 4 records ($p\le0.023$). The format-matched null below was run at rank 64 and on raw states only.
The drift of D2 at 8 records stays positive at every rank in GLM-4-9B (layer 32: 1.3, 2.3, 2.1 and 1.3 standard deviations; at $r=128$ the 1-record value turns negative) and grows with the rank in Llama-3.2-3B (layer 24: 0.7, 1.0, 2.4 and 5.6). The main text's D2 numbers are the $r=64$ column at each probe's first-crossing layer of Table~\ref{tab:e3} (24 and 14); the sweep here is at layers 32 and 24.
A prospective prediction, which asks whether the state at one record predicts which questions leave $a-b$ by four records beyond the present margin, also depends on the size of the state probe. With 16 principal components the state exceeded the margin at 3 of 4 layers in Qwen3-4B (0.60, 0.58, 0.69 and 0.34 against 0.37), 3 of 4 in GLM-4-9B (0.75, 0.72, 0.88 and 0.79 against 0.74) and 3 of 3 in Llama-3.2-3B (0.86, 0.78 and 0.78 against 0.72); with 8 components Qwen3-4B's state gives 0.57, 0.37, 0.58 and 0.38, and with 32 it gives 0.54, 0.65, 0.66 and 0.40. For leaving by 32 records Llama-3.2-3B's state is below the margin at every layer and size. The main text uses the long-horizon forecast below.

\paragraph{Digit-matched control.}
In the 20 main questions $a-b$ is one digit and $a+b$ two, so the length of a result could cue a departure from $a-b$.
A second set of 20 questions, drawn with a different rule from disjoint operands, has both $a-b$ and $a+b$ two-digit with different first digits (Appendix~\ref{app:prompts}); the three models were run on them with the same prompts and settings in conditions T, A and B.
\begin{table}[h]
\centering\scriptsize
\caption{Digit-matched control. Addition records (condition B) on the paper's 20 questions (orig: $a-b$ one digit, $a+b$ two) and on 20 fresh questions with both answers two-digit (digit). Cells: keeps $a-b$ / answers exactly $a+b$ / neither, of 20; $p$: Fisher exact test of leaving $a-b$ between the item sets. T: no records.}
\label{tab:digit}
\setlength{\tabcolsep}{3pt}
\begin{tabular}{llrccc}
\toprule
Model & Symbol & $k$ & orig & digit & $p$\\
\midrule
GLM-4-9B & $-$ & T & 20/0/0 & 20/0/0 & 1.00\\
 &  & 1 & 20/0/0 & 19/0/1 & 1.00\\
 &  & 2 & 14/0/6 & 12/1/7 & 0.74\\
 &  & 4 & 16/0/4 & 13/2/5 & 0.48\\
 &  & 8 & 17/1/2 & 11/2/7 & 0.08\\
 &  & 32 & 20/0/0 & 15/1/4 & 0.05\\
\midrule
GLM-4-9B & $\sim$ & T & 20/0/0 & 16/0/4 & 0.11\\
 &  & 1 & 4/10/6 & 0/14/6 & 0.11\\
 &  & 2 & 3/12/5 & 2/14/4 & 1.00\\
 &  & 4 & 1/17/2 & 1/18/1 & 1.00\\
 &  & 8 & 0/17/3 & 1/18/1 & 1.00\\
 &  & 32 & 0/19/1 & 0/17/3 & 1.00\\
\midrule
Llama-3.2-3B & $-$ & T & 20/0/0 & 20/0/0 & 1.00\\
 &  & 1 & 20/0/0 & 20/0/0 & 1.00\\
 &  & 2 & 20/0/0 & 20/0/0 & 1.00\\
 &  & 4 & 18/0/2 & 19/0/1 & 1.00\\
 &  & 8 & 16/0/4 & 15/0/5 & 1.00\\
 &  & 32 & 17/0/3 & 18/0/2 & 1.00\\
\midrule
Llama-3.2-3B & $\sim$ & T & 20/0/0 & 10/0/10 & $<$0.01\\
 &  & 1 & 7/1/12 & 9/1/10 & 0.75\\
 &  & 2 & 5/0/15 & 7/2/11 & 0.73\\
 &  & 4 & 1/0/19 & 6/2/12 & 0.09\\
 &  & 8 & 1/1/18 & 1/3/16 & 1.00\\
 &  & 32 & 2/1/17 & 3/1/16 & 1.00\\
\midrule
Qwen3-4B & $-$ & T & 20/0/0 & 20/0/0 & 1.00\\
 &  & 1 & 20/0/0 & 20/0/0 & 1.00\\
 &  & 2 & 11/1/8 & 14/1/5 & 0.51\\
 &  & 4 & 7/1/12 & 10/1/9 & 0.52\\
 &  & 8 & 6/0/14 & 6/2/12 & 1.00\\
 &  & 32 & 9/0/11 & 3/2/15 & 0.08\\
\midrule
Qwen3-4B & $\sim$ & T & 13/3/4 & 3/11/6 & $<$0.01\\
 &  & 1 & 6/2/12 & 8/3/9 & 0.74\\
 &  & 2 & 2/6/12 & 2/8/10 & 1.00\\
 &  & 4 & 1/4/15 & 1/12/7 & 1.00\\
 &  & 8 & 1/8/11 & 1/16/3 & 1.00\\
 &  & 32 & 1/12/7 & 0/15/5 & 1.00\\
\bottomrule
\end{tabular}
\end{table}
Table~\ref{tab:digit} gives conditions T and B (condition A, subtraction records, keeps $a-b$ on 17 to 20 of 20 in both sets). For the minus sign the resistance to adoption does not depend on the cue: with 32 addition records the three models leave $a-b$ on 24 of 60 control questions (14 of 60 main questions) and answer exactly $a+b$ on 3 (0).
Departures are about as frequent without the cue in Llama-3.2-3B (2 against 3) and more frequent in GLM-4-9B (5 against 0) and Qwen3-4B (17 against 11), so the cue did not invite departure.
The tilde's no-records prior is item-dependent: on the control questions Qwen3-4B answers $a+b$ without records on 11 of 20 (3 of 20 on the main questions) and Llama-3.2-3B answers neither $a-b$ nor $a+b$ on 10 (0).
The tilde rows of the table therefore do not replicate the main questions at dose 0, and we draw no conclusion from them.

\paragraph{Format-matched null for the context commutator.}
Theorem~\ref{thm:perm} needs the real commutator and the null commutator to be exchangeable under the null hypothesis.
The neutral ``Notes:'' block of the first runs matches the records in token count but not in format, so a new capture adds the block R: four addition records drawn with their own seed (in this capture they share no operand pair with the addition block or the question), placed after the addition block (BR) or before it (RB).
R has the same format and the same rule as the addition block and no conflicting content.
GLM-4-9B and Llama-3.2-3B tokenize numbers as whole tokens, so A, B, R and N are 33 tokens for every question; Qwen3-4B tokenizes digits, so R (45 to 48 tokens) matches B (45 to 48) within two tokens and exceeds A (42 to 45) by one to five, a small residual length mismatch; no Qwen3-4B cell survives the multiplicity correction, so no positive conclusion depends on it.
Each model's capture holds AB, BA, RB, BR, NB and BN at 4 subtraction records and 4 or 32 addition records on the 20 main questions.
\begin{table}[h]
\centering\scriptsize
\caption{Context commutator against the format-matched null (R: four addition records of other operands), whitened at rank 64, from one capture per model. Cell: median over 20 questions of $\Omega(A,B)/\Omega(B,R)$ (one-sided sign-flip $p$). Bold: $p<0.05/56$. $n_c$: questions whose answer changes with the order. Layers 8, 16, 24, 32 and the last layer; Llama-3.2-3B has no layer 32.}
\label{tab:fnull}
\setlength{\tabcolsep}{2.5pt}
\begin{tabular}{llrccccc r}
\toprule
Model & Sym. & $k_B$ & L8 & L16 & L24 & L32 & Last & $n_c$\\
\midrule
Qwen3-4B & $-$ & 4 & 1.09 (0.07) & 1.13 (0.003) & 1.42 (0.02) & 1.00 (0.28) & 1.09 (0.04) & 6\\
 & $-$ & 32 & 1.11 (0.01) & 1.10 (0.002) & 1.42 (0.03) & 1.35 (0.03) & 1.33 (0.02) & 10\\
 & $\sim$ & 4 & 1.00 (0.59) & 1.12 (0.06) & 1.01 (0.14) & 1.22 (0.03) & 1.14 (0.17) & 12\\
 & $\sim$ & 32 & 1.10 (0.006) & 1.12 (0.008) & 1.07 (0.10) & 1.12 (0.07) & 1.07 (0.14) & 8\\
\midrule
GLM-4-9B & $-$ & 4 & 1.04 (0.09) & 0.94 (0.43) & \textbf{1.67 ($1\times10^{-6}$)} & 1.35 (0.05) & 1.18 (0.34) & 1\\
 & $-$ & 32 & 1.04 (0.14) & 1.01 (0.51) & 1.21 (0.02) & 1.24 (0.09) & 0.87 (0.61) & 0\\
 & $\sim$ & 4 & 0.98 (0.24) & 1.07 (0.08) & \textbf{1.52 ($2\times10^{-5}$)} & \textbf{2.17 ($2\times10^{-5}$)} & 1.47 (0.008) & 10\\
 & $\sim$ & 32 & 1.12 (0.02) & 1.04 (0.25) & 1.18 (0.005) & \textbf{2.58 ($3\times10^{-5}$)} & \textbf{2.22 ($8\times10^{-5}$)} & 15\\
\midrule
Llama-3.2-3B & $-$ & 4 & 1.04 (0.10) & 1.27 (0.12) & 1.06 (0.05) & -- & 1.03 (0.62) & 0\\
 & $-$ & 32 & 1.10 (0.22) & 1.16 (0.07) & 0.98 (0.74) & -- & 0.80 (0.97) & 1\\
 & $\sim$ & 4 & 1.14 (0.04) & \textbf{1.27 ($8\times10^{-4}$)} & 1.14 (0.05) & -- & 1.14 (0.006) & 6\\
 & $\sim$ & 32 & 0.98 (0.39) & \textbf{1.46 ($3\times10^{-4}$)} & 1.10 (0.11) & -- & 0.93 (0.42) & 5\\
\bottomrule
\end{tabular}
\end{table}
Table~\ref{tab:fnull} gives $\Omega(A,B)/\Omega(B,R)$.
The ratio exceeds 1 at $p<0.05$ in 24 of the 56 cells and in 7 after a Bonferroni correction over all 56: GLM-4-9B's minus sign at layer 24 (1.67, $p=10^{-6}$, 20 of 20 questions), its tilde at layers 24, 32 and 40 (1.52 to 2.58), and Llama-3.2-3B's tilde at layer 16 (1.27, 1.46).
Qwen3-4B reaches 1.42 at layer 24 ($p=0.02$ and 0.03 at the two doses) and nothing survives the correction.
In the same capture the Notes null gives 0.76 ($p=1.0$) for GLM-4-9B's minus sign at layer 24 with 4 records, the strong-prior cell above, and reproduces Table~\ref{tab:grid} (GLM-4-9B tilde at layer 32: 2.66, $p=3\times10^{-5}$; the same three cells survive Bonferroni: the tilde at layer 32 with 4 and 32 records and at layer 40 with 32, of which Table~\ref{tab:grid} shows the 32-record rows), and $\Omega(B,R)$ is smaller than $\Omega(B,N)$ in 51 of 56 cells (ratios 0.23 to 1.10): swapping a block of prose against records moves the state more than swapping two agreeing record blocks, so the Notes null was the more conservative of the two.
One prompt of the capture is duplicated: the no-records prompt of question 009 with the minus sign coincides with one of the 1,000 reference prompts (the same template and operands), as it does in the first runs; it enters no swap and is one of 500 covariance rows.

\paragraph{Forecasting borderline questions.}
The two cells whose long runs end with mixed outcomes are Qwen3-4B's minus sign and Llama-3.2-3B's tilde (the rule, fixed before the states were read: between 20\% and 80\% of the questions have a median log-odds over 64 to 1,024 records below zero; 11 and 9 of 20 do).
For each of their 40 questions the target is whether the median log-odds over 64 to 1,024 addition records is below zero (20 are), and every predictor sees only the question alone and the prompts with 1 and 2 addition records.
The bounded law on doses 0 to 2 fits a ceiling per question with one scale per cell on three points, so in Qwen3-4B's cell its scale ran to the edge of the grid and the predictor reduces to the drop of the log-odds by dose 2; the ranking is unaffected.
Trained predictors (the state, and the state with the three log-odds and the law's prediction) are fitted per cell under repeated stratified 5-fold cross-validation over questions (10 repeats), the layer chosen inside each training fold from $\{8,16,24,32\}$ ($\{8,16,24\}$ for Llama-3.2-3B, which has 28 layers) by an inner 5-fold cross-validation; the state is whitened at rank 64 and reduced to 8 principal components.
A leave-one-question-out design was tried first and dropped: with 40 questions its held-out intercept shift pushes every trained predictor below chance.
\begin{table}[h]
\centering\small
\caption{Forecasting which borderline question ends past zero at 64 to 1,024 records (Qwen3-4B minus sign and Llama-3.2-3B tilde; 40 questions, 20 end past zero), from the question alone and the prompts with 1 and 2 addition records. Within-cell AUC with a bootstrap 95\% interval over questions; Spearman: within-cell rank correlation with how far past zero the question ends. Trained predictors: repeated stratified 5-fold cross-validation over questions, layer chosen inside the training folds (8 state components).}
\label{tab:forecast}
\begin{tabular}{lcc}
\toprule
Information at prediction time & AUC [95\%] & Spearman\\
\midrule
anchor $L(0)$ & 0.52 [0.31, 0.71] & +0.08\\
margin $L(2)$ & 0.63 [0.43, 0.80] & +0.26\\
bounded law, doses 0 to 2 & 0.65 [0.45, 0.84] & +0.28\\
whitened state at dose 2 & 0.73 [0.55, 0.89] & +0.46\\
state with the three log-odds and the law (doses 0 to 2) & 0.77 [0.58, 0.91] & +0.58\\
\midrule
bounded law, doses to 8 (six more records) & 0.73 [0.52, 0.90] & +0.50\\
\bottomrule
\end{tabular}
\end{table}
Table~\ref{tab:forecast} gives the result.
The state after two records (0.73) matches the law fitted with six more records (0.73), and the combination has the highest point estimate (0.77). The paired differences over questions are $+0.12$ [$-0.08$, $+0.32$] for the combination against the law on the same doses and $+0.05$ [$-0.13$, $+0.21$] against the law on doses to 8. Neither gain is established at this sample size.
Per cell, the combination reaches 0.85 in Qwen3-4B (law on doses 0 to 2: 0.64) and the state alone 0.75 in Llama-3.2-3B (0.67).
With 16 principal components instead of 8 the state gives 0.66 and the combination 0.72, so the result is also sensitive to the size of the probe.
A trained combination of the four behavioral numbers alone gives 0.61, below the untrained law.

\FloatBarrier
\section{DISTANCE FUNCTIONS: A SWEEP OF THE DYNAMIC PARTIAL~FUNCTION}
\label{app:dpf}
This appendix supports one sentence of Section~\ref{sec:related}: distances that downweight large coordinate differences depend on the axes, so Theorem~\ref{thm:inv} does not cover them. It runs the dynamic partial function on the analysis coordinates as a control for that axis dependence; it is not a test of the function on the native feature axes it was designed~for.
\paragraph{Setting.}
The dynamic partial function (DPF) of two prompts keeps the $m$ smallest squared differences between their $r=64$ coordinates and drops the rest; $m=64$ is the Euclidean distance.
We let the data choose $m$ by sweeping $m\in\{8,16,32,48,64\}$ at every second layer, on the whitened coordinates of Section~\ref{sec:estimation} and on the unwhitened principal directions.
A prompt is scored by the share of flips among its 7 nearest prompts from other questions (four folds of whole questions, five repeats), and we report the within-condition AUC of Section~\ref{sec:exp-state}.
\paragraph{Result.}
Keeping only $m=8$ coordinates is worse than the Euclidean distance on average over layers (Table~\ref{tab:dpf}), and no value of $m$ wins at every layer.
Choosing the best $m$ at each layer, on the same data, adds at most 0.03 to the best Euclidean AUC.
A random rotation of the 64 coordinates changes the AUC of $m=8$ by 0.05, 0.06 and 0.09 on average over layers and changes the Euclidean AUC by 0.0000, so DPF with $m<r$ depends on the axes and Theorem~\ref{thm:inv} does not cover it.
Every nearest-neighbour score stays below the linear probe (0.94, 0.82 and 0.84 in Table~\ref{tab:e3}).
\begin{table}[h]
\centering
\small
\caption{DPF sweep. Best AUC: best layer, whitened coordinates. Change at $m=8$: mean over layers of AUC($m=8$) minus AUC($m=64$). Rotation: mean absolute change of AUC($m=8$) under a random rotation, whitened coordinates.}
\label{tab:dpf}
\setlength{\tabcolsep}{3pt}
\begin{tabular}{lccccc}
\toprule
 & \multicolumn{2}{c}{Best AUC} & \multicolumn{2}{c}{Change at $m=8$} & Rotation\\
Model & $m=64$ & any $m$ & white & raw & $m=8$\\
\midrule
Qwen3-4B & 0.865 & 0.876 & $-0.051$ & $-0.069$ & 0.047\\
Llama-3.2-3B & 0.737 & 0.756 & $-0.020$ & $-0.021$ & 0.057\\
GLM-4-9B & 0.762 & 0.795 & $-0.065$ & $-0.093$ & 0.089\\
\bottomrule
\end{tabular}
\end{table}
\paragraph{Limit.}
We ran the sweep only on the 64 principal directions.
DPF was designed for feature axes such as the model's own hidden dimensions, which we did not test.

\FloatBarrier
\section{WHERE THE LINES REACH THE ANSWER}
\label{app:readout}

This appendix is exploratory and gives the details behind the last paragraph of Section~\ref{sec:exp-word}.
It asks at which depth the effect of the usage lines in the word task becomes readable by the model's own answer readout, and which blocks carry it there.
The analyses below were designed after the word results of Appendix~\ref{app:word} were known, on the same stored runs.
One part is a test: the switch rule and two predictions were written down before the hidden states of Llama-3.2-1B and Llama-3.1-8B were analysed (their word prompts had already been run), and they are scored below exactly as written.

\paragraph{Indexing.}
The state $L_l$ at layer $l$ is the residual state that enters block $l$, so block $l$ maps $L_l$ to $L_{l+1}=L_l+a_l+u_l$, with $a_l$ the attention output and $u_l$ the MLP output at the answer position (GLM-4-9B adds the outputs of its post-attention and post-MLP norms).
A change that block $l$ writes is first visible in $L_{l+1}$.
We call the layer at which an alignment first holds the \emph{first sustained readout-code transition} (a state index) and the block across which the readout change grows most the \emph{jump block} (a block index); it is chosen from the readout alone, so whether it also carries the causal effect is tested separately.

\paragraph{Readout direction.}
The answer is one letter, so the model's decision is the margin $m=o_B-o_A$ between the logits $o_A,o_B$ of the letters A and B.
With the final RMS norm $n(h)=\gamma\odot h/\sqrt{h^\T h/d+\epsilon}$, the margin of a state $h$ is $m(h)=(w_B-w_A)^\T n(h)=g^\T h/\sqrt{h^\T h/d+\epsilon}$, with $g=\gamma\odot(w_B-w_A)$, $\gamma$ the gain of the norm and $w_A,w_B$ the two letters' rows of the output matrix.
So $g$ is the direction of the numerator and fixes the decision boundary $m=0$; it is not in general the gradient of $m$.
Applied to an intermediate state, this readout is the logit lens; the last stored state is already normalized, and there $g=w_B-w_A$.
Intervention effects below are always measured on the final margin, after the later blocks recompute.
All cosines below are taken in the whitened coordinates $z=\mathrm{diag}(1/\sigma)V^\T(h-\mu)$ of each layer (64 leading directions of the 1,000 reference prompts of the run, as in Section~\ref{sec:estimation}), where a linear readout $g$ becomes the covector $g_z=\sigma\odot(V^\T g)$; inside this analysis space the cosines do not depend on the analyst's coordinates.
Before each analysis we recompute the stored logit lens from the checkpoint's output rows and final-norm gain; they agree to within 0.1 logits (0.02 to 0.03 in the three discovery~models).

\paragraph{Sense part and letter part.}
In half of the items sense 1 is option A and in the other half option B (Section~\ref{sec:exp-word}).
In each half we take the difference between the mean whitened states of reference prompts whose sentence makes sense 2 clear and those that make sense 1 clear.
Half the sum of the two differences is the sense part $S$; half their difference, signed so that it points from letter A toward letter B, is the letter part $L$, the component that depends on which letter names which sense.
The push of the lines, the B-only prompt at the largest dose minus the same item without lines, averaged over items within each half, splits the same way into $D_S$ and $D_L$.
A cosine $\cos(L,g)>0$ says that the part of the state that differs between the two letter assignments points along the readout.
It measures orientation, not strength: the exact change of the margin is reported separately, in logits.
Permutation nulls: for $L$, the half labels are shuffled within each sense among these prompts; for $D_L$, among items; 500 shuffles, one-sided.
A half label belongs to an item, and each item has about 8 (F1) or 13 (F3) of these prompts per form, so the prompts of one item need not be exchangeable with those of another.
We therefore repeated every test of this appendix with a null that shuffles the half labels among items, moving all of an item's prompts together (2,000 shuffles; 5,000 for the joint test below).
We also calibrated both nulls on the real states, with 200 placebo half labels per unit and layer drawn among items and balanced against the true ones, so that the real letter effect cancels.
On the grid layers, the average placebo rejection rate at the 0.05 level was 0.5 to 1.6\% under the prompt-level null and 2.0 to 2.8\% under the item-level null (the push: 1.9 to 3.4\%), below the nominal level for this construction; single layers of single units, with 200 placebos each, reach up to 12\%.
Every switch layer, the scoring of both predictions and every result of the global test below are the same under either null.

\paragraph{The switch rule and the predictions, fixed in advance.}
The grid is every fourth layer for models with at least 28 layers and every second for Llama-3.2-1B (16 layers; 1/8 of depth, as for Llama-3.1-8B), plus the last layer.
A unit is a model, family (F1, F3) and form (real, twin).
The switch layer of the letter code is the earliest sampled layer at which $\cos(L,g)$ exceeds its null ($p<0.05$) there and at the next sampled layer; at the last sampled layer that layer alone suffices.
The push switch is the same rule for $\cos(D_L,g)$.
Primary prediction: in each of Llama-3.1-8B and Llama-3.2-1B, in at least 3 of its 4 units, a letter-code switch exists before the last layer and at or after one third of depth, and a push switch lies within one sampled layer of it.
Secondary prediction (directional): the median relative switch depth of the 8B and 1B units is below that of the Qwen3-4B and GLM-4-9B units.
No exact layer was predicted, and differences in relative depth smaller than one grid step (0.10 to 0.14) are not interpreted.

\paragraph{Results on the grid.}
Table~\ref{tab:switch} gives the switch layers.
In the three discovery models the letter code and the push switch at the same sampled layer in all 12 units.
After the switch every letter-code cosine beats its null under both nulls; before it none does at two consecutive sampled layers.
Isolated earlier hits (under the item-level null, 7 of the 92 letter-code tests before the switches of the five models) do not meet the two-layer rule.
In the two added models the primary prediction is met in 4 of 4 units each (layer 20 of 32 and 12 of 16, with the push at the same layer).
The secondary prediction is not met: the median depth is 0.69 for the added models against 0.68 for Qwen3-4B and GLM-4-9B.
Relative depth ranges from 0.57 (Llama-3.2-3B) to 0.75 (Llama-3.2-1B) and does not follow parameter count.
In GLM-4-9B, Llama-3.1-8B and Llama-3.2-1B the letter code points against the readout one grid step before the switch ($\cos(L,g)$ down to $-0.23$, $-0.35$ and $-0.20$); the one-sided test does not count this.

\begin{table}[!htbp]
\centering\footnotesize
\caption{Readout-code emergence on the sampling grid (exploratory; rule and predictions fixed before the hidden states of Llama-3.1-8B and Llama-3.2-1B were analysed). $s$: switch layer, the earliest sampled layer at which the cosine of the mapping-dependent letter component with the readout, $\cos(L,g)$, exceeds its permutation null ($p<0.05$, 500 shuffles) there and at the next sampled layer; the push switch (the same rule for $\cos(D_L,g)$) falls on the same layer in all 20 units (12 of the discovery models and 8 of the added models). Ranges over the four units (F1, F3; real, twin). $D_L$: the letter component of the lines' effect on the state (B-only at the largest dose minus no lines). Llama-3.2-1B uses a grid of 2 layers, the same fraction of depth (1/8) as 4 of 32.}
\label{tab:switch}
\setlength{\tabcolsep}{3pt}
\begin{tabular}{lrrr|rr|r}
\toprule
 & & & & \multicolumn{2}{c|}{$\cos(L,g)$} & $\cos(D_L,g)$\\
Model & Layers & Grid & $s$ (depth) & one step before $s$ & at $s$ & at $s$\\
\midrule
Qwen3-4B & 36 & 4 & 24 (67\%) & $+0.13$ to $+0.19$ & $+0.27$ to $+0.47$ & $+0.28$ to $+0.40$\\
GLM-4-9B & 40 & 4 & 28 (70\%) & $-0.23$ to $+0.06$ & $+0.36$ to $+0.55$ & $+0.28$ to $+0.43$\\
Llama-3.2-3B & 28 & 4 & 16 (57\%) & $-0.05$ to $+0.08$ & $+0.24$ to $+0.46$ & $+0.32$ to $+0.38$\\
Llama-3.1-8B & 32 & 4 & 20 (62\%) & $-0.35$ to $+0.11$ & $+0.27$ to $+0.52$ & $+0.26$ to $+0.40$\\
Llama-3.2-1B & 16 & 2 & 12 (75\%) & $-0.20$ to $-0.09$ & $+0.31$ to $+0.54$ & $+0.18$ to $+0.40$\\
\bottomrule
\end{tabular}
\end{table}

\paragraph{Single layers.}
We repeated the analysis at every layer from 8 layers before to 4 after the grid switch, in the three discovery models (this applies the rule to single layers and is descriptive, not the test above).
Table~\ref{tab:dense} shows that the exact readout change jumps across one block.
In Qwen3-4B the letter code is already aligned at layers 18 and 19, drops at 20, and holds in every unit from layer 24 on; in Llama-3.2-3B it is aligned in some units at layers 11, 13 and 14 and drops at 12 and 15.
These earlier hits change the margin by less than 1 logit, so we read them as weakly oriented precursors and place the first sustained transition at layer 24 in Qwen3-4B, 25 in GLM-4-9B (where the 4-layer grid gave 28) and 16 in Llama-3.2-3B.
The jump blocks are 24, 24 and 15.
In the three discovery models the jump blocks were selected from the same stored data on which their effects are reported, so those effects may be inflated by the selection and this localization is exploratory rather than held out; the rule for the added models below was fixed before their component results.
In GLM-4-9B the margin change rises to 18 to 29 logits at layers 30 to 32 and falls to 7 to 11 at the last layer.

\begin{table}[!htbp]
\centering\footnotesize
\caption{Single-layer profile around the jump block $l$ (exploratory): $\cos(L,g)$ and the exact change of the readout margin toward sense 2 caused by the lines ($\Delta m$, logits; B-only at the largest dose minus no lines), at the input $L_l$ and the output $L_{l+1}$ of block $l$ and at the last layer. Ranges over the four units.}
\label{tab:dense}
\setlength{\tabcolsep}{4pt}
\begin{tabular}{lr|rr|rr|r}
\toprule
 & & \multicolumn{2}{c|}{$\cos(L,g)$} & \multicolumn{2}{c|}{$\Delta m$} & $\Delta m$\\
Model & Block $l$ & at $L_l$ & at $L_{l+1}$ & at $L_l$ & at $L_{l+1}$ & last layer\\
\midrule
Qwen3-4B & 24 & $+0.27$ to $+0.47$ & $+0.34$ to $+0.56$ & $+0.5$ to $+0.8$ & $+8.7$ to $+14.4$ & $+26.5$ to $+42.9$\\
GLM-4-9B & 24 & $-0.23$ to $+0.06$ & $+0.29$ to $+0.49$ & $-0.5$ to $+0.2$ & $+3.2$ to $+4.7$ & $+7.0$ to $+10.7$\\
Llama-3.2-3B & 15 & $+0.02$ to $+0.15$ & $+0.24$ to $+0.46$ & $+0.1$ to $+0.4$ & $+4.3$ to $+5.2$ & $+8.8$ to $+11.6$\\
\bottomrule
\end{tabular}
\end{table}

\paragraph{An exploratory global test across layers.}
The per-layer tests are many, so we also summarize each model with one permutation test over a dense range of layers (every layer from 6 or 8 before the grid switch to 4 or 8 after it, and the last).
For each layer, unit and signal we standardize the cosine by its permutation null, $Z=(\cos-\text{null mean})/\text{null sd}$, take $J(l)$, the smallest of the eight $Z$ values, and compare $T=\max_l J(l)$ with its permutation distribution (5,000 replicates; one shuffle per replicate and unit, shared across layers, which keeps the dependence between layers); the same distribution gives a single-step adjusted $p$ for each layer.
The reported Monte Carlo $p$ is 0.0002, the resolution of 5,000 shuffles, in each of the five models ($T=1.89$ to $2.14$; with the item-level null for $L$, $T=1.80$ to $2.12$), and 0.001 after a Bonferroni correction over the five models.
This rejects the global null in which every label is shuffled; it does not show that each of the eight signals is non-null at a layer, which is what the grid rule above tests unit by unit, and it gives no confidence statement about the onset layer.
Descriptively, the adjusted $p$ stays below 0.05 at every layer from layer 21 on in Qwen3-4B, 25 in GLM-4-9B, 13 in Llama-3.2-3B, 18 in Llama-3.1-8B and 11 in Llama-3.2-1B, with earlier isolated hits at layers 17 to 19 in Qwen3-4B and at layer 9 in Llama-3.2-1B.
These onsets can come before the transitions above, because $J>0$ only requires every one of the eight cosines to lie above its null mean.
The mean margin change jumps in one block in Llama-3.1-8B, from $+0.1$ logits at layer 17 to $+5.4$ at layer 18 (jump block 17, after a dip to $-0.5$ at layers 14 to 16 that comes with the anti-alignment of Table~\ref{tab:switch}).
In Llama-3.2-1B it grows over several blocks ($+0.5$, $+1.7$, $+4.3$ and $+7.0$ at layers 11 to 14), so there the decision is not written in one block; the rule fixed in advance names block 13, the largest step.

\paragraph{Which blocks carry the lines' effect.}
We recorded $a_l$ and $u_l$ at the answer position for every block, on the reference prompts and on the B-only and no-lines prompts of each item.
Checks: the recorded layer inputs equal the stored states exactly, the margins equal the stored log-odds to $5\times10^{-7}$, and replacing every block's outputs by the no-lines ones gives the no-lines margin exactly.
To patch, we give one block type (attention or MLP), in one band of four blocks, the same item's no-lines outputs at the answer position, let the later blocks recompute, and read the margin.
The normalized causal patch effect is $(\bar m_B-\bar m_P)/(\bar m_B-\bar m_0)$, a ratio of means over items, with $m_B$, $m_0$ and $m_P$ the margins toward sense 2 of the B-only, no-lines and patched runs.
Table~\ref{tab:patch} shows the bands around the jump block.
No band ending before $b-1$ moves the margin by more than 0.04 of the effect.
Attention in band $b$ removes 0.54 to 0.69 of the effect in Qwen3-4B, 0.52 to 0.61 in GLM-4-9B and 0.74 to 0.82 in Llama-3.2-3B.
The MLPs of the same band remove 0.05 to 0.32, 0.40 to 0.58 and 0.27 to 0.58; later MLPs add more in Qwen3-4B and Llama-3.2-3B, while in GLM-4-9B the MLPs of blocks 36 to 39 work against the lines ($-0.29$ to $-0.49$), in line with the fall of its margin after layer 32.
Effects are not additive: a patch changes what later blocks compute, and the effects of different bands sum to more than 1.
Normalization, nonlinear recomputation and compensation by later blocks can therefore contribute to sub-additive or negative effects; we do not interpret these numbers as an additive circuit decomposition.
So the lines' effect on the answer passes through attention at the answer position in a few blocks near the transition, with the MLPs amplifying it in Qwen3-4B and Llama-3.2-3B and, late in GLM-4-9B, opposing it.

\begin{table}[!htbp]
\centering\footnotesize
\caption{Normalized causal patch effects (exploratory). One block type in one band of four blocks gets the same item's no-lines increments at the answer position; the entry is the fraction of the lines' effect on the answer margin that this removes (ratio of means over items, B-only at the largest dose). Bands are named relative to the band $b$ that holds the jump block (block 24 in Qwen3-4B and GLM-4-9B, block 15 in Llama-3.2-3B). Effects are not additive across bands. Early: the largest absolute effect of any band ending before $b-1$. Late MLP: the smallest effect among the MLP bands after $b+1$ (negative: the band works against the lines).}
\label{tab:patch}
\setlength{\tabcolsep}{3pt}
\begin{tabular}{lll r r|rrr|rrr|r}
\toprule
 & & & Effect & Early & \multicolumn{3}{c|}{Attention} & \multicolumn{3}{c|}{MLP} & Late MLP\\
Model & Unit & & (logits) & & $b-1$ & $b$ & $b+1$ & $b-1$ & $b$ & $b+1$ & (blocks)\\
\midrule
Qwen3-4B & F1 & real & $+27.4$ & $0.02$ & $+0.17$ & $+0.59$ & $+0.25$ & $+0.04$ & $+0.23$ & $+0.29$ & $+0.26$ (32--35)\\
 & F1 & twin & $+26.5$ & $0.02$ & $+0.22$ & $+0.69$ & $+0.20$ & $+0.04$ & $+0.32$ & $+0.28$ & $+0.26$ (32--35)\\
 & F3 & real & $+43.0$ & $0.02$ & $+0.23$ & $+0.55$ & $+0.22$ & $+0.02$ & $+0.05$ & $+0.24$ & $+0.20$ (32--35)\\
 & F3 & twin & $+27.8$ & $0.03$ & $+0.25$ & $+0.54$ & $+0.17$ & $+0.05$ & $+0.26$ & $+0.25$ & $+0.33$ (32--35)\\
GLM-4-9B & F1 & real & $+8.2$ & $0.03$ & $+0.32$ & $+0.58$ & $+0.17$ & $+0.15$ & $+0.54$ & $+0.03$ & $-0.29$ (36--39)\\
 & F1 & twin & $+7.0$ & $0.02$ & $+0.25$ & $+0.52$ & $+0.15$ & $+0.17$ & $+0.45$ & $-0.01$ & $-0.48$ (36--39)\\
 & F3 & real & $+10.6$ & $0.02$ & $+0.48$ & $+0.61$ & $+0.11$ & $+0.17$ & $+0.40$ & $+0.10$ & $-0.49$ (36--39)\\
 & F3 & twin & $+8.9$ & $0.04$ & $+0.42$ & $+0.55$ & $+0.20$ & $+0.31$ & $+0.58$ & $+0.04$ & $-0.46$ (36--39)\\
Llama-3.2-3B & F1 & real & $+11.2$ & $0.02$ & $+0.03$ & $+0.74$ & $-0.05$ & $+0.02$ & $+0.27$ & $+0.22$ & $+0.28$ (20--23)\\
 & F1 & twin & $+8.8$ & $0.03$ & $+0.04$ & $+0.78$ & $+0.01$ & $+0.02$ & $+0.40$ & $+0.30$ & $+0.30$ (24--27)\\
 & F3 & real & $+11.1$ & $0.03$ & $+0.06$ & $+0.77$ & $+0.07$ & $-0.02$ & $+0.34$ & $+0.26$ & $+0.23$ (20--23)\\
 & F3 & twin & $+11.7$ & $0.04$ & $+0.12$ & $+0.82$ & $+0.10$ & $+0.00$ & $+0.58$ & $+0.27$ & $+0.31$ (20--23)\\
\bottomrule
\end{tabular}
\end{table}

\paragraph{The jump block.}
An independent second capture reproduces every band effect of Table~\ref{tab:patch} exactly.
Inside the window we then patched single blocks, attention and MLP together, insertions, and parts of the change (Table~\ref{tab:mech}).
Removing the attention output of the jump block alone removes 0.26 to 0.45 of the lines' effect in Qwen3-4B, where no other single block of the window exceeds 0.08 in absolute value, 0.58 to 0.69 in Llama-3.2-3B (other blocks at most 0.19), and 0.28 to 0.42 in GLM-4-9B, which shares the work with the attention of block 23 (0.17 to 0.29) and with its MLPs.
In the band of four blocks that holds it, removing attention and MLP together removes 0.55 to 0.84 of the effect and sends back up to all of the choices the lines had flipped (10 of 10 and 12 of 12 in GLM-4-9B's real units), but less than the sum of the two removals in all 12 units (by 0.05 to 0.56 of the effect), so the two parts overlap: the MLP may reuse what attention wrote, or both write the same thing; this test does not tell which.
The effect runs in both directions: the attention output of the B-only run, put into the no-lines run at the same block, produces 0.20 to 0.54 of the effect.
It is mostly a letter signal shared across items. For each item the donor is the next item in order (wrapping around) of the same form whose sense-2 letter is the same, or the opposite; its attention change (B-only minus no lines) at the answer position is added to the item's no-lines run, and the later blocks recompute. The change of another item adds about as much when the letter of sense 2 is the same (0.18 to 0.53), and pushes the other way when it is the opposite letter ($-0.08$ to $-0.47$), at a similar norm (ratio 1.0 to 1.6). Inserting another item's increment assumes that increments add linearly across prompts; the patched state may lie off the model's usual states, so these insertions are read as evidence about direction, not as a faithful counterfactual.
Removing only the component of the attention change along the readout direction $g$ removes as much as removing the whole change or more in Qwen3-4B and Llama-3.2-3B (0.35 to 0.79 against 0.26 to 0.69) and somewhat less in GLM-4-9B (0.27 to 0.34 against 0.28 to 0.42), while removing the part outside the span of the sense, letter and readout directions removes $-0.04$ to $+0.08$ (a separate intervention, not the complement of the readout part alone).
That component is 8 to 17\% of the change's norm in the whitened metric but 40 to 82\% of its raw norm, so it is small only in the metric of Section~\ref{sec:estimation}, where the large raw directions of the state are scaled down.
So the transition is localized and causal in all three models, but its implementation differs: one attention block writes it in Qwen3-4B (block 24) and Llama-3.2-3B (block 15), while in GLM-4-9B attention and MLP share it over blocks 23 to 27.

\begin{table}[!htbp]
\centering\footnotesize
\caption{At the jump block $l$ (in parentheses), exploratory; upper part: the discovery models ($l$ from the single-layer profile); lower part: the added models ($l$ chosen by a rule fixed before these results; in Llama-3.2-1B the attention that matters is at block 10, see the text): normalized causal patch effects at the answer position, as fractions of the lines' effect on the margin (ratios of means over items). Removal: the block's attention, MLP or both outputs are replaced with the same item's no-lines values. Insertion: the attention output of the B-only run is put into the no-lines run of the same item (own), or the attention change (B-only minus no lines) of another item is added, from the same or the opposite letter group (norm ratio 1.0 to 1.6); negative: pushes away from sense 2. Direction: only one part of the attention change is removed, its component along the readout direction $g$ in the whitened metric (in parentheses its share of the change's whitened and raw norm), or its part outside the span of the sense, letter and readout directions.}
\label{tab:mech}
\setlength{\tabcolsep}{2.2pt}
\begin{tabular}{ll|rrr|rrr|rrr}
\toprule
 & & \multicolumn{3}{c|}{Removal at $l$} & \multicolumn{3}{c|}{Insertion of attention at $l$} & \multicolumn{3}{c}{Part of the attention change removed}\\
Model ($l$) & Unit & attn & MLP & both & own & same group & opposite & all & $g$ (norm share) & outside\\
\midrule
Qwen3-4B (24) & F1 real & $+0.44$ & $+0.09$ & $+0.46$ & $+0.47$ & $+0.38$ & $-0.37$ & $+0.44$ & $+0.53$ (0.10, 0.71) & $+0.07$\\
 & F1 twin & $+0.45$ & $+0.12$ & $+0.47$ & $+0.54$ & $+0.50$ & $-0.46$ & $+0.45$ & $+0.61$ (0.11, 0.78) & $+0.05$\\
 & F3 real & $+0.32$ & $+0.02$ & $+0.32$ & $+0.52$ & $+0.53$ & $-0.12$ & $+0.32$ & $+0.35$ (0.09, 0.81) & $+0.00$\\
 & F3 twin & $+0.26$ & $+0.08$ & $+0.30$ & $+0.32$ & $+0.32$ & $-0.32$ & $+0.26$ & $+0.45$ (0.08, 0.74) & $+0.02$\\
GLM-4-9B (24) & F1 real & $+0.42$ & $+0.25$ & $+0.57$ & $+0.36$ & $+0.29$ & $-0.30$ & $+0.42$ & $+0.27$ (0.08, 0.40) & $+0.08$\\
 & F1 twin & $+0.30$ & $+0.18$ & $+0.40$ & $+0.49$ & $+0.45$ & $-0.47$ & $+0.30$ & $+0.27$ (0.10, 0.45) & $+0.04$\\
 & F3 real & $+0.39$ & $+0.19$ & $+0.40$ & $+0.38$ & $+0.37$ & $-0.08$ & $+0.39$ & $+0.34$ (0.12, 0.60) & $+0.02$\\
 & F3 twin & $+0.28$ & $+0.20$ & $+0.45$ & $+0.20$ & $+0.18$ & $-0.18$ & $+0.28$ & $+0.27$ (0.10, 0.43) & $+0.03$\\
Llama-3.2-3B (15) & F1 real & $+0.58$ & $+0.04$ & $+0.61$ & $+0.51$ & $+0.44$ & $-0.32$ & $+0.58$ & $+0.66$ (0.14, 0.66) & $+0.02$\\
 & F1 twin & $+0.62$ & $+0.06$ & $+0.66$ & $+0.46$ & $+0.46$ & $-0.41$ & $+0.62$ & $+0.79$ (0.16, 0.78) & $-0.04$\\
 & F3 real & $+0.64$ & $+0.08$ & $+0.66$ & $+0.49$ & $+0.53$ & $-0.30$ & $+0.64$ & $+0.71$ (0.17, 0.82) & $+0.02$\\
 & F3 twin & $+0.69$ & $+0.17$ & $+0.74$ & $+0.30$ & $+0.30$ & $-0.31$ & $+0.69$ & $+0.72$ (0.16, 0.79) & $+0.08$\\
\midrule
Llama-3.1-8B (17) & F1 real & $+0.52$ & $+0.05$ & $+0.54$ & $+0.48$ & $+0.31$ & $-0.32$ & $+0.52$ & $+0.60$ (0.16, 0.73) & $+0.02$\\
 & F1 twin & $+0.40$ & $+0.06$ & $+0.42$ & $+0.48$ & $+0.46$ & $-0.44$ & $+0.40$ & $+0.58$ (0.16, 0.76) & $-0.05$\\
 & F3 real & $+0.47$ & $+0.04$ & $+0.49$ & $+0.56$ & $+0.54$ & $-0.18$ & $+0.47$ & $+0.47$ (0.22, 0.76) & $-0.00$\\
 & F3 twin & $+0.36$ & $+0.13$ & $+0.44$ & $+0.30$ & $+0.31$ & $-0.29$ & $+0.36$ & $+0.32$ (0.21, 0.72) & $+0.02$\\
Llama-3.2-1B (13) & F1 real & $+0.05$ & $+0.24$ & $+0.27$ & $+0.03$ & $-0.00$ & $-0.01$ & $+0.05$ & $+0.04$ (0.02, 0.10) & $+0.01$\\
 & F1 twin & $+0.07$ & $+0.32$ & $+0.34$ & $+0.01$ & $+0.02$ & $-0.03$ & $+0.07$ & $+0.04$ (0.01, 0.09) & $+0.03$\\
 & F3 real & $-0.01$ & $+0.22$ & $+0.24$ & $+0.07$ & $+0.04$ & $+0.04$ & $-0.01$ & $-0.00$ (0.01, 0.05) & $-0.02$\\
 & F3 twin & $-0.02$ & $+0.18$ & $+0.20$ & $+0.00$ & $+0.02$ & $-0.03$ & $-0.02$ & $+0.01$ (0.01, 0.06) & $-0.05$\\
\bottomrule
\end{tabular}
\end{table}

\paragraph{The added models.}
For Llama-3.1-8B and Llama-3.2-1B the jump block was fixed by a rule written before their component results: among the blocks $l$ within one grid step of the switch layer $s$ of Table~\ref{tab:switch} ($s-\text{step}\le l<s+\text{step}$), the one with the largest increase of the readout change from $L_l$ to $L_{l+1}$ (mean over the four units, from the single-layer profile of the joint test), with a window of four blocks on either side.
It names block 17 in Llama-3.1-8B (an increase of 5.3 logits, 2.9 more than any other block) and block 13 in Llama-3.2-1B (2.69 against 2.60 for block 12).
Llama-3.1-8B behaves like Qwen3-4B and Llama-3.2-3B (Table~\ref{tab:mech}): attention at block 17 alone removes 0.36 to 0.52 of the lines' effect (MLP 0.04 to 0.13; no other single block of the window more than 0.25), inserting it produces 0.30 to 0.56 and reproduces 9 of 10, 12 of 12, 7 of 11 and 8 of 8 flipped choices, another item's change adds 0.31 to 0.54 with the same letter and $-0.18$ to $-0.44$ with the opposite one, and its readout component alone removes 0.32 to 0.60.
Removal and insertion differ for boundary crossings: in F1 twin words, removing block 17's attention sends back none of the 12 flipped choices, while inserting it reproduces all 12.
The attention of the earlier band, blocks 12 to 15, also removes 0.37 to 0.58, so block 17 is a strong causal site, not the only one.
In Llama-3.2-1B the rule names a block where the margin grows, not where the letter direction is written: attention at block 13 removes $-0.02$ to $+0.07$ and its MLP 0.18 to 0.32, while attention at block 10, which writes the state at which the joint alignment begins (layer 11), removes 0.50 to 0.72 and sends back 11 of the 12 choices flipped in F1 real words.
This mismatch illustrates a limitation of intermediate readout alignment: projecting an intermediate residual state through the final readout need not identify the block with the largest causal influence after subsequent normalization and nonlinear computation.
Attention in blocks 8 to 11 removes 0.85 to 0.90 of the effect; in blocks 12 to 15, attention and MLP removed together remove 0.90 to 0.92, more than the sum of the two removals, unlike in the other four models.
So the effect passes through several depths in Llama-3.2-1B, and the interventions do not identify a single block that converts meaning into an answer.

\paragraph{Where the answer position attends.}
With eager attention at the window blocks, the answer position puts 0.02 to 0.22 of its attention on the usage lines at the jump block (mean over heads and items, B-only at the largest dose), up to 0.65 in single heads, and spreads its attention more widely than without lines.
Across items, the attention mass on the lines does not predict the item's patch effect (Spearman $|\rho|\le0.36$, $p\ge0.12$) except in GLM-4-9B's commands ($-0.63$ and $-0.72$, $n=12$, uncorrected).
The eager pass differs from the main runs in the margin by up to 4.5 logits on margins of up to 40, so we use it only for the attention weights.

\paragraph{Word states in the added models.}
With the analysis of Appendix~\ref{app:word} (main layers 24 and last for Llama-3.1-8B, 12 and last for Llama-3.2-1B, whose 16 layers have no layer 24), the context gap is positive in all 8 units of each model.
The item-adjusted tracking survives Holm's correction in 1 of 8 units in Llama-3.1-8B and 5 of 8 in Llama-3.2-1B.
In Llama-3.1-8B the letter explains much of the answer within a cell ($R^2=0.20$ to $0.56$), with a preference for B of 1.2 to 2.0 in log-odds; when the item's no-lines position is fitted instead of subtracted, the position tracks the log-odds in F1 ($r=+0.21$ to $+0.51$ from layer 12 on, one-sided $p\le0.001$; $+0.18$ to $+0.47$ with the letter also fitted) but not consistently in F3.

\paragraph{What is not claimed.}
The alignment is an orientation in the reference-whitened space of one layer, and the switch layer is located on a sampling grid.
The patching acts at the answer position only, so it does not show how the lines' information reaches that position, and we do not claim that a single block or head converts the meaning into a letter.
In the added models, insertion and direction-selective removal were run only at the block named by the rule, so the writer at block 10 of Llama-3.2-1B is located by removal alone.

\end{document}